\documentclass[10pt,twocolumn,letterpaper]{article}
\usepackage[pagenumbers]{iccv}
\usepackage[T1]{fontenc}
\usepackage{microtype,amsmath,amssymb,mathtools,amsthm,multirow,array,tabularx,tikz,algorithm,algorithmic}

\theoremstyle{definition}

\theoremstyle{remark}

\definecolor{iccvblue}{rgb}{0.21,0.49,0.74}
\usepackage[pagebackref,breaklinks,colorlinks,allcolors=iccvblue]{hyperref}
\def\paperID{*****}
\def\confName{ICCV}
\def\confYear{2027}
\title{Size Matters in Anomaly Detection, Especially for Small Defects}
\author{Joongwon Chae$^{1,2,*}$ \quad Lihui Luo$^{1,*}$ \quad Yang Liu$^{1}$ \quad Yiyi Cai$^{1}$ \quad Roger Guangxuan Liu$^{1}$\\
Wenjie Li$^{3}$ \quad Peiwu Qin$^{4}$ \quad Ilmoon Chae$^{2,\dagger}$ \quad Runming Wang$^{1,\dagger}$\\[0.4em]
{\normalsize $^{1}$Tsinghua University, China \quad $^{2}$RatelSoft, Republic of Korea}\\
{\normalsize $^{3}$Shanghai Innovation Institute, China \quad $^{4}$Chinese Medicine Guangdong Laboratory, China}\\[0.2em]
{\small $^{*}$Equal contribution \enspace $^{\dagger}$Corresponding authors: \texttt{ilmoon.chae@ratelsoft.co.kr}, \texttt{runmingwang@sz.tsinghua.edu.cn}}\\
{\small Code: \url{https://github.com/jw-chae/LiNA}}}
\graphicspath{{figures/}}
\begin{document}
\maketitle
\begin{abstract}
Trained and training-free anomaly detectors alike almost always use a $28 \times 28$ patch grid inherited from default backbone inputs. Is that grid really optimal for defects only a few pixels wide? Enlarging the input hits two obstacles: memory selection slows down sharply, and image AUROC, the metric usually checked first, barely moves or drops. On the anomaly map, however, localization improves substantially across detectors and benchmarks. We introduce LiNA, a training-free detector that keeps a finer grid and resolves each obstacle in turn. A fixed-size random memory bounds search cost, whitened residuals across two self-supervised encoders improve ranking, and an image-guided filter aligns outlines to object edges. Because compressing peaks for sharp outlines buries small defects in pooled image scores, LiNA reads its shared features twice: a linear map ranks images, and a nonlinear map localizes defects. LiNA reaches 83.7\% pixel AP on MVTec AD and 67.4\% on VisA with the highest image AUROC, and with the same setting achieves 62.5\% pixel AP on Real-IAD.
\end{abstract}

\section{Introduction}
\label{sec:intro}

Trained and training-free industrial anomaly detectors alike treat a $28 \times 28$ feature grid almost as a fixed rule. PatchCore \citep{roth2022patchcore} feeds 224-pixel images to a ResNet and reads $28 \times 28$ and $14 \times 14$ feature maps. Dinomaly \citep{guo2025dinomaly}, INP-Former \citep{luo2025inpformer} and ProCon \citep{coProCon} feed 392-pixel images to a 14-pixel vision transformer and land on the same $28 \times 28$ grid. A backbone default quietly became a benchmark convention. \textbf{Is a $28 \times 28$ grid really optimal when a defect is only a few pixels wide?}

What happens if we leave a detector untouched and simply feed it a larger image? First, greedy memory selection slows down sharply as the patch count grows, taking 16 to 22 times longer. At the same time, image AUROC (I-AUROC), the metric most comparisons check first, fails to improve and often drops. Enlarging the input from 256 to 384 pixels on MVTec AD \citep{bergmannMVTecADComprehensive2019} lowers I-AUROC by 2.7 points for RD4AD \citep{deng2022rd4ad} and 3.1 points for ReContrast \citep{guo2023recontrast} \citep{guo2025dinomaly}, while a patch-memory detector also dips slightly on VisA \citep{zou2022spot} and Real-IAD \citep{wang2024realiad}. Judged by I-AUROC alone, higher resolution looks like wasted computation.

\begin{figure*}[t]
\centering
\includegraphics[width=\textwidth]{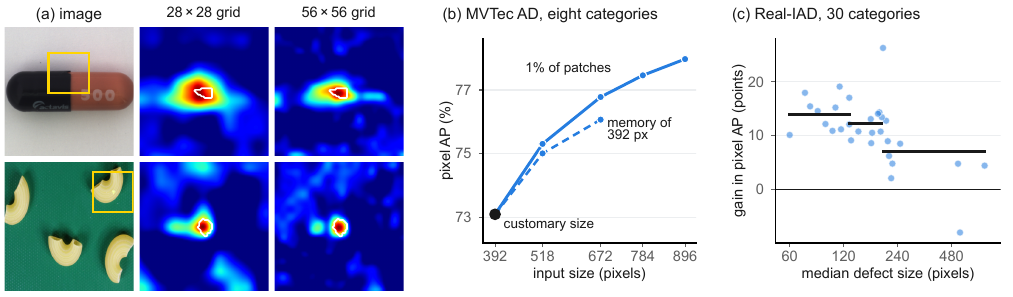}
\caption{Larger input to an unchanged detector (DINOv2 ViT-B/14). (a) Defects smaller than one $28 \times 28$ patch on MVTec AD (top) and VisA (bottom) at equal memory size. Maps show the yellow box with white ground-truth contours, displaying the median-gain image among defects of at least 20 pixels and under one patch (4 and 204 images). (b) Pixel AP on eight MVTec AD categories storing 1\% of patches (solid) or the 392-pixel count (dashed). (c) P-AP gain from 392 to 896 pixels on 30 Real-IAD categories against median defect size; lines show means over ten categories each.}
\label{fig:size}
\end{figure*}

Looking at the anomaly map tells a very different story. In Figure~\ref{fig:size}a, a hairline crack on a capsule and a tiny chip on a piece of macaroni are each smaller than one patch of a $28 \times 28$ grid. The coarse map blurs them across surrounding background, whereas a finer grid isolates the defect. Across the 204 VisA images with defects smaller than one patch (at least 20 pixels), pixel average precision (P-AP) improves on 85\% of images by 23.5 points on average. Enlarging only the input raises mean P-AP by 5.0 to 11.0 points across all five benchmarks we test (Table~\ref{tab:size}), and four other published detectors gain as well (Section~\ref{sec:main_results}). A saturated image metric had been hiding a large localization gain.

\textbf{Once we move to a finer grid, what if we fix the remaining issues and add filtering?} Addressing the search bottleneck first, we replace greedy coreset selection with a fixed-size random memory per layer, searched in two coarse-to-fine stages (Table~\ref{tab:ladder}). To strengthen feature ranking on those fine grids, we then pair two dense self-supervised encoders and whiten their residuals so that high-variance normal directions do not dominate distances.

What if we also add filtering to clean up the blocky patch borders? Even on a fine grid, patch responses step coarsely across object edges. Drawing on guided haze filtering \citep{he2013guided}, we compress large peaks, align pose and use the input photograph itself to guide the map along real contours. Defect outlines snap to object boundaries, pushing P-AP up further across all three large benchmarks (the nonlinear map in Table~\ref{tab:ladder}).

Right at that step, however, an unexpected reversal occurs. Where localization is sharpest, I-AUROC drops to 97.8\% on VisA and 89.8\% on Real-IAD, below the coarse-grid baseline where we started.

\textbf{Why does a map with cleaner outlines rank a defective image below a normal one?} In Figure~\ref{fig:key}a, the linear map scores a chipped piece of macaroni at 5.29 and a normal one at 3.81, keeping the right order. After nonlinear compression and guided filtering, however, the chipped sample drops to 1.90 while the normal sample scores 2.00, flipping their rank. Because an image score averages the top few hundred pixels, a tiny defect fills only a fraction of them, so compressing extreme peaks flattens the spike that separated it from background noise. Once the cause is clear, the fix costs almost nothing: LiNA (\emph{Linear and Nonlinear Anomaly maps}) reads its shared whitened features twice, using the linear map to rank images and the nonlinear map to localize defects. As a result, image AUROC rebounds to 99.1\% and 92.6\% while P-AP remains untouched.

\begin{table}[t]
\centering
\caption{From a $28 \times 28$ grid to LiNA (\%). Rows 1--2 test ProCon (DINOv2 ViT-B/14) at $28^2$ and $42^2$; rows 3--5 use LiNA's two encoders ($42^2$, $40^2$; row 3 at seed 0). Compression, alignment and guided filtering form the nonlinear map, and LiNA restores linear ranking.}
\label{tab:ladder}
\scriptsize
\setlength{\tabcolsep}{1.8pt}
\begin{tabular}{@{}lcccccc@{}}
\toprule
& \multicolumn{2}{c}{MVTec AD} & \multicolumn{2}{c}{VisA} & \multicolumn{2}{c}{Real-IAD} \\
\cmidrule(lr){2-3}\cmidrule(lr){4-5}\cmidrule(l){6-7}
& P-AP & I-AUROC & P-AP & I-AUROC & P-AP & I-AUROC \\
\midrule
Customary input ($28^2$) & 75.01 & 99.64 & 56.61 & 98.52 & 51.47 & 91.76 \\
Larger input ($42^2$) & 78.09 & 99.70 & 60.91 & 98.66 & 58.51 & 91.87 \\
\midrule
+ 2 encoders, whitening & 80.07 & 99.86 & 65.50 & 99.12 & 60.37 & 92.63 \\
+ nonlinear map & 83.68 & 99.82 & 67.44 & 97.77 & 62.51 & 89.79 \\
+ linear ranking (LiNA) & \textbf{83.68} & \textbf{99.86} & \textbf{67.44} & \textbf{99.13} & \textbf{62.51} & \textbf{92.63} \\
\bottomrule
\end{tabular}
\end{table}

Together without training, LiNA reaches 83.7\% P-AP on MVTec AD and 67.4\% on VisA with the best I-AUROC (Table~\ref{tab:main}), leading the best per-category trained detector by 13.2 and 16.6 points and ProCon by 8.4 and 10.5. With the same configuration, it achieves 62.5\% P-AP on Real-IAD and 80.8\% on KolektorSDD2 \citep{bozic2021mixed}, again with the highest I-AUROC on both (Table~\ref{tab:transfer}).

\paragraph{Contributions.}
We show across five benchmarks and five detectors that the $28 \times 28$ grid holds back localization while I-AUROC hides the gain. We explain why map refinement hurts image ranking across five encoders, and introduce LiNA, combining fixed fine-grid memories, whitened dual-encoder residuals and separate linear and nonlinear readouts.

\section{Related Work}
\label{sec:related}

\paragraph{Patch-memory and trained detectors.}
SPADE \citep{cohen2020spade}, PaDiM \citep{defard2021padim} and PatchCore \citep{roth2022patchcore} compare patches with stored normal features, and later work extends this to self-supervised transformers \citep{oquab2023dinov2,simeoni2025dinov3} using patches \citep{damm2025anomalydino}, a subspace \citep{lendering2026subspacead} or other test images \citep{li2024musc}. Recent memory studies also examine which normal candidates enter the bank \citep{chae2026composition,chae2026boundary} and route unlabeled test images across frozen category banks without retraining \citep{chae2026gcr}. LiNA follows this family and, like PaDiM, whitens distances, but estimates one covariance per layer from residuals rather than one per position from features. Other detectors train a decoder, student or flow on normal images \citep{zavrtanik2021draem,deng2022rd4ad,zhang2023destseg,liu2023simplenet,gudovskiy2022cflow,yu2021fastflow,batzner2024efficientad,guo2025dinomaly,luo2025inpformer}; since they lead MVTec AD and VisA in image AUROC, we include two in our comparison.

\paragraph{Input size.}
At 1,000 pixels or more, detectors use tiles \citep{rolih2024divide} or two branches \citep{zhang2025hiad}, whereas on common benchmarks input size is usually a fixed setting. Dinomaly gains 4.1 points of P-AP on MVTec AD from 280 to 392 pixels while I-AUROC stays at 99.6\% \citep{guo2025dinomaly}, and AnomalyDINO \citep{damm2025anomalydino} offers 448- and 672-pixel variants with better maps at 672. SubspaceAD \citep{lendering2026subspacead} reads 672 pixels, yet its metrics barely move past 448 because they omit P-AP, where we see clear gains (Section~\ref{sec:main_results}). We isolate the grid from memory size across five benchmarks and link the gain to defect size.

\paragraph{From a map to an image score.}
PatchCore reweights the maximum by memory density \citep{roth2022patchcore}, whereas StructCore compares multiple map statistics against normal images \citep{chae2026structcore}. Rather than changing how a map is pooled, we change which map is pooled. While PR and ROC curves weight errors differently \citep{davis2006pr}, we show that defect size decides when P-AP and I-AUROC diverge.

\paragraph{Concurrent work.}
Concurrent papers investigate normal-memory reconstruction \citep{coProCon} and implicit score weights \citep{coTARA}, whereas we focus on map resolution and separate readouts.

\section{Is a $28 \times 28$ Grid Enough?}
\label{sec:size}

\begin{table*}[t]
\centering
\caption{ProCon (one memory per layer, $B=1$) at three input sizes (\%), keeping encoder (DINOv2 ViT-B/14), layers, view, scoring and evaluator fixed at 1\% memory. Rows report means over three memory seeds (one on Real-IAD), and 95\% intervals resample categories.}
\label{tab:size}
\small
\setlength{\tabcolsep}{5pt}
\begin{tabular}{@{}lc*{7}{c}l@{}}
\toprule
 & & \multicolumn{3}{c}{Image} & \multicolumn{4}{c}{Pixel} & \\
\cmidrule(lr){3-5}\cmidrule(lr){6-9}
Benchmark & Pixels & AUROC & AP & F1 & AUROC & AP & F1 & AUPRO & Gain in P-AP {\scriptsize [95\% CI]} \\
\midrule
MVTec AD & 392 & 99.64 & 99.87 & 99.10 & 98.18 & 75.01 & 71.91 & 95.06 & \\
 & 588 & 99.70 & 99.89 & 99.17 & 98.29 & 78.09 & 73.96 & 95.81 & $+3.08$ {\scriptsize$[1.94, 4.21]$} \\
 & 896 & \textbf{99.72} & \textbf{99.90} & \textbf{99.24} & \textbf{98.43} & \textbf{80.04} & \textbf{75.18} & \textbf{96.19} & $+5.03$ {\scriptsize$[3.23, 6.77]$} \\
\midrule
VisA & 392 & 98.52 & 98.59 & 96.18 & 98.80 & 56.61 & 58.23 & 93.72 & \\
 & 588 & \textbf{98.66} & \textbf{98.72} & \textbf{96.31} & 98.89 & 60.91 & 61.48 & 95.25 & $+4.30$ {\scriptsize$[2.63, 6.34]$} \\
 & 896 & 98.38 & 98.45 & 95.82 & \textbf{98.96} & \textbf{63.46} & \textbf{62.87} & \textbf{95.98} & $+6.85$ {\scriptsize$[4.02, 10.41]$} \\
\midrule
Real-IAD & 392 & 91.76 & \textbf{89.01} & 82.85 & 98.88 & 51.47 & 53.24 & 94.95 & \\
 & 588 & \textbf{91.87} & 88.89 & \textbf{83.06} & \textbf{98.92} & 58.51 & 58.44 & 96.24 & $+7.03$ {\scriptsize$[5.90, 8.12]$} \\
 & 896 & 91.58 & 88.47 & 82.52 & 98.84 & \textbf{62.52} & \textbf{61.40} & \textbf{96.63} & $+11.05$ {\scriptsize$[8.85, 13.16]$} \\
\midrule
MPDD & 392 & 97.02 & 98.36 & 96.78 & \textbf{97.66} & 53.16 & 55.26 & 94.49 & \\
 & 588 & \textbf{98.02} & \textbf{98.83} & 97.27 & 97.58 & 55.41 & 57.19 & \textbf{94.75} & $+2.25$ {\scriptsize$[-1.81, 6.40]$} \\
 & 896 & 97.77 & 98.53 & \textbf{97.48} & 97.54 & \textbf{58.68} & \textbf{59.67} & 94.71 & $+5.53$ {\scriptsize$[-3.40, 14.96]$} \\
\midrule
BTAD & 392 & 94.50 & 98.31 & 95.77 & 96.48 & 69.47 & 66.14 & 71.95 & \\
 & 588 & \textbf{95.12} & 98.32 & 96.21 & 96.95 & 72.04 & 68.15 & 75.22 & $+2.57$ {\scriptsize$[-0.17, 5.71]$} \\
 & 896 & 94.84 & \textbf{98.40} & \textbf{96.54} & \textbf{97.55} & \textbf{74.59} & \textbf{69.61} & \textbf{77.85} & $+5.12$ {\scriptsize$[-1.73, 14.93]$} \\
\bottomrule
\end{tabular}
\end{table*}

\paragraph{A controlled comparison.}
We test ProCon \citep{coProCon}, which stores 1\% of normal patches from four layers and scores each test patch by its distance to a weighted mean of five references. Resizing each image to $8/7$ of the target input size and taking the center crop keeps the field of view identical across scales. Only the patch grid grows, from $28 \times 28$ at 392 pixels to $42 \times 42$ at 588 and $64 \times 64$ at 896.

As shown in Table~\ref{tab:size}, P-AP rises by 5.03 points on MVTec AD, 6.85 on VisA and 11.05 on Real-IAD. Mean P-AP also increases by 5.53 and 5.12 points on the smaller MPDD \citep{jezek2021mpdd} and BTAD \citep{mishra2021vtadl} benchmarks, although their 95\% intervals span zero, while per-region overlap (AUPRO) rises on all five. Across the three large benchmarks, roughly three fifths of the total gain already appear at 588 pixels.

\paragraph{Why the gain stayed hidden.}
By contrast, I-AUROC moves by at most 0.2 points across the three large benchmarks and actually declines on VisA and Real-IAD, losing 2.2 points on \emph{macaroni 2}. Any study that screens image-level metrics first would therefore stop at or below 588 pixels.

\paragraph{Small defects gain most.}
A coarse patch only flags that its area looks unusual, so smaller defects mark excess background. On Real-IAD, P-AP gain and median defect size have a Spearman rank correlation of $-0.63$, so the ten smallest-defect categories gain 13.9 points on average versus 7.1 for the ten largest (Figure~\ref{fig:size}c).

\paragraph{More patches or a larger memory?}
Because fixed-fraction memory grows with input size, we separate the two on eight MVTec AD categories (Figure~\ref{fig:size}b). Growing memory lifts P-AP from 73.10\% at 392 pixels to 77.97\% at 896, while fixing the patch count at its 392-pixel budget still reaches 76.07\% at 672, four fifths of the gain. Test detail thus matters more than reference count, keeping memory compact.

\begin{table}[t]
\caption{Two patch grids ($28^2$ vs.\ $56^2$) across five frozen encoders in the same random-memory 5-NN detector ($\le 131{,}072$ patches/layer), reporting P-AP (\%) and I-AUROC change $\Delta$I-AUC (points).}
\label{tab:encsize}
\centering
\footnotesize
\setlength{\tabcolsep}{2.5pt}
\begin{tabular}{@{}lcccccc@{}}
\toprule
& \multicolumn{3}{c}{MVTec AD} & \multicolumn{3}{c}{VisA} \\
\cmidrule(lr){2-4}\cmidrule(lr){5-7}
Frozen encoder & $28^2$ & $56^2$ & $\Delta$I-AUC & $28^2$ & $56^2$ & $\Delta$I-AUC \\
\midrule
DINOv2 ViT-B/14 & 75.70 & \textbf{78.93} & $+0.04$ & 55.49 & \textbf{61.57} & $+0.14$ \\
DINOv3 ViT-B/16 & 77.63 & \textbf{79.76} & $+0.05$ & 56.73 & \textbf{61.18} & $-0.03$ \\
WideResNet-50 & 61.34 & \textbf{71.17} & $+1.51$ & 36.82 & \textbf{49.82} & $+8.68$ \\
\midrule
CLIP ViT-B/16 & \textbf{74.87} & 73.50 & $-0.70$ & \textbf{49.95} & 48.68 & $-0.92$ \\
ImageNet ViT-B/16 & \textbf{74.87} & 74.47 & $-0.48$ & \textbf{51.97} & 51.15 & $+1.21$ \\
\bottomrule
\end{tabular}
\end{table}

\paragraph{Which encoders see more?}
Does every frozen backbone benefit from a finer grid? Holding a random-memory residual detector fixed at the same patch budget, Table~\ref{tab:encsize} doubles the grid from $28 \times 28$ to $56 \times 56$ across five pretrained encoders ($392 \to 784$ pixels for ViT-B/14, $448 \to 896$ for ViT-B/16, and $224 \to 448$ for WideResNet-50). DINOv2, DINOv3 and WideResNet-50 gain 2.1 to 13.0 points of P-AP on both benchmarks, with all six intervals excluding zero. By contrast, CLIP \citep{radford2021clip} and the ImageNet-supervised ViT-B/16 \citep{dosovitskiy2021vit} lose 0.4 to 1.4 points, and three of their four I-AUROC values drop. Both were pretrained at 224 pixels ($14 \times 14$ patches), so an 896-pixel ($56 \times 56$) input stretches their position embeddings fourfold per side. Testing 224-pixel ViTs thus hid the resolution gain as well. LiNA pairs DINOv2 and DINOv3 instead, yet turning fine patch distances into both a sharp mask and an image score exposes a second conflict.

\section{One Map, Two Questions}
\label{sec:why}

Industrial inspection also asks whether to reject each product, and most detectors answer both localization and detection from a single map \citep{roth2022patchcore,guo2025dinomaly}, pooling pixel responses into an image score. Although a fine-grid map can be refined until its borders trace defect outlines cleanly, this section shows that refinement helps localization while harming image ranking, and explains why.

\begin{figure*}[t]
\centering
\includegraphics[width=\textwidth]{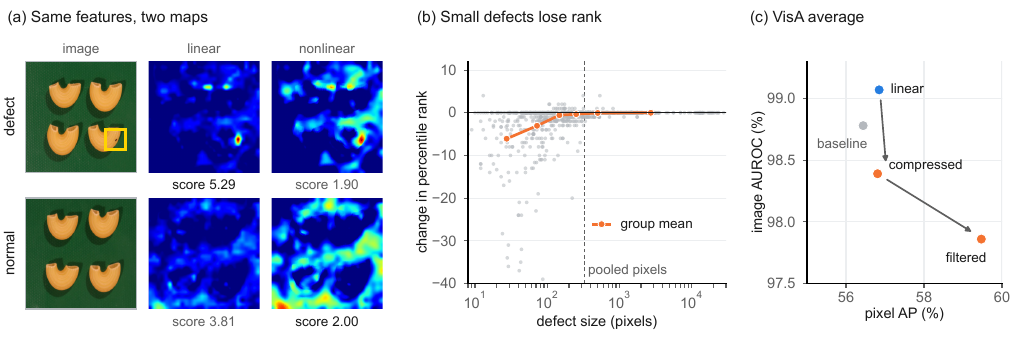}
\caption{Two maps produced from the same features (DINOv2 ViT-B/14, VisA). (a) On the nonlinear map, a chipped macaroni receives a lower image score than a normal sample, whereas the linear map preserves the correct order. The yellow box marks the defect, and among images in this category losing at least 5 percentile points we show the median loss. (b) Rank shift of each defective image among normal images of its category when moving from the linear to the nonlinear map (1,200 images; one point at $-60$ lies outside the axis). The dashed line marks the 327 pixels entering the image score. (c) Together, compression and guided filtering raise pixel AP while lowering image AUROC.}
\label{fig:key}
\end{figure*}

\subsection{A Controlled Comparison}

Holding the encoder (DINOv2 ViT-B/14), the customary 392-pixel input ($28 \times 28$ patches), the memory and the neighbors fixed, we vary only the post-distance operations. Table~\ref{tab:control} reports VisA performance when the image score averages the top 0.5\% of pixels.

\begin{table}[t]
\centering
\caption{Different maps computed from identical features on VisA (12 categories, seed 0, \%). Errors count misordered pairs of one normal and one defective image out of 96,200. Whitening improves both tasks and yields the linear map, whereas the next two steps form the nonlinear map and trade ranking accuracy for localization.}
\label{tab:control}
\small
\setlength{\tabcolsep}{4pt}
\begin{tabular}{lcccc}
\toprule
Map & P-AP & AUPRO & I-AUROC & Errors \\
\midrule
Residual norm & 56.44 & 93.91 & 98.78 & 1,253 \\
+ whitening & 56.85 & \textbf{95.29} & \textbf{99.07} & \textbf{1,000} \\
+ compression & 56.81 & 94.65 & 98.39 & 1,725 \\
+ guided filter & \textbf{59.47} & 94.60 & 97.86 & 2,295 \\
\bottomrule
\end{tabular}
\end{table}

Whitening the residuals improves every metric and produces a linear map in which each pixel averages standardized distances. From there, two steps yield the nonlinear map: compression applies $\operatorname{asinh}$ to each value, and the guided filter \citep{he2013guided} fits a local linear function of the input image so the map adopts its object edges. Together, these steps raise P-AP by 2.62 points, yet they also more than double the number of misordered image pairs and reduce I-AUROC across all 12 categories.

\subsection{Small Defects Lose Rank}

Let the image score be the mean of the $k$ largest pixels. If a defect with response $z_d$ covers $a<k$ pixels while the remaining $k-a$ pixels carry the background response $z_b$, the score is
\begin{equation}
s = \frac{a}{k}\, z_d + \Bigl(1-\frac{a}{k}\Bigr) z_b .
\label{eq:pool}
\end{equation}
Consider a defect with $a/k=0.2$, $z_d=30$ and $z_b=1$ compared against a normal image whose $k$ largest pixels all equal 3. The defective image wins on the linear map (6.8 versus 3), whereas after $\operatorname{asinh}$ compression it falls behind (1.52 versus 1.82). Thus, although a monotonic transform preserves pixel ordering, it can invert the order of their averages. By contrast, when $a \ge k$ the score contains only defect pixels, so a monotonic function cannot reverse the comparison against a uniform normal image.

Defects on VisA are frequently this small: the image score averages 327 of the $256 \times 256$ pixels, and in 9 of the 12 categories the median defect covers fewer. If averaging drives the rank drop, smaller defects should suffer more. Measuring each defective image's percentile change among the normal images of its category yields a positive rank correlation with log defect size in all 12 categories (mean 0.32). Consequently, defects below their category's median size cause 85\% of the new ordering errors: images with fewer than 50 defect pixels lose 5.9 percentile points on average, whereas those exceeding 327 lose only 0.04 (Figure~\ref{fig:key}b).

\subsection{Which Step Has Which Effect}
\label{sec:factorial}

\begin{table}[t]
\centering
\caption{Compression and filtering disentangled on LiNA's dual-encoder features (\%, seed 0, without alignment). \emph{Guided} denotes the edge-preserving filter and \emph{Gaussian} denotes the linear-map filter, so the first and last rows correspond to the linear and nonlinear maps.}
\label{tab:factorial}
\small
\setlength{\tabcolsep}{3.2pt}
\begin{tabular}{llcccc}
\toprule
& & \multicolumn{2}{c}{MVTec AD} & \multicolumn{2}{c}{VisA} \\
\cmidrule(lr){3-4}\cmidrule(lr){5-6}
Scale & Filter & P-AP & I-AUROC & P-AP & I-AUROC \\
\midrule
Linear & Gaussian & 80.07 & \textbf{99.86} & 65.50 & \textbf{99.12} \\
Linear & Guided & 80.77 & 99.81 & \textbf{67.51} & 98.95 \\
Compressed & Gaussian & 81.79 & 99.85 & 65.64 & 98.61 \\
Compressed & Guided & \textbf{82.85} & 99.79 & 67.46 & 98.03 \\
\bottomrule
\end{tabular}
\end{table}

Because the nonlinear map combines two distinct steps, we separate them on LiNA's features (Table~\ref{tab:factorial}). Guided filtering raises P-AP by 0.70 to 1.06 points on MVTec AD and by 1.81 to 2.00 points on VisA, with all four intervals excluding zero. Compression likewise adds 1.71 to 2.07 points on MVTec AD, whereas it leaves VisA P-AP unchanged. Image ranking absorbs the cost: on VisA, compression lowers I-AUROC by 0.51 points without filtering and by 0.92 points with it, whereas the filter alone costs 0.16 points.

\subsection{The Effect Is General}
\label{sec:area}
\label{sec:encoders}

\paragraph{Pooled area.}
On VisA, the ranking loss scales with the number $k$ of averaged pixels, just as Eq.~(\ref{eq:pool}) predicts. Compression costs 0.51 points of I-AUROC at $k=327$ ($[0.14, 1.00]$) yet vanishes at $k=33$, and signed square-root compression and clipping behave similarly. On ten Real-IAD categories containing even smaller defects, the linear map retains a 1.14-point lead even when only the single largest pixel is scored. Because the linear map outranks the nonlinear map at every pooled area we tested on both benchmarks (Supplement~\ref{app:area}), choosing the right map achieves what tuning the pooling cannot.

\paragraph{Encoders.}
The same ranking loss recurs across four additional encoders: DINOv3, CLIP \citep{radford2021clip}, ImageNet-supervised ViT-B/16 \citep{dosovitskiy2021vit} and WideResNet-50. On VisA, refinement lowers their I-AUROC by 0.79 to 1.77 points, with all four intervals excluding zero, while simultaneously raising P-AP for the three transformers (Supplement~\ref{app:encoders}).

\section{LiNA}
\label{sec:method}

\begin{figure*}[t]
\centering
\includegraphics[width=\textwidth]{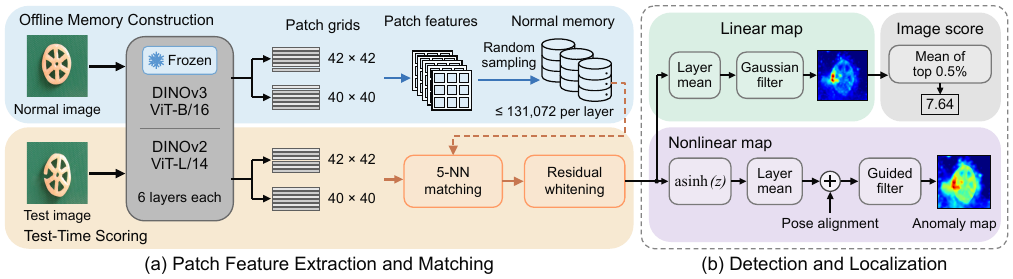}
\caption{Overview of LiNA on a defective VisA \emph{fryum} image. (a) Offline, random patch features from six frozen layers each of DINOv3 ViT-B/16 ($42 \times 42$) and DINOv2 ViT-L/14 ($40 \times 40$) populate a normal memory capped at 131,072 patches per layer. At test time, five-neighbor matching and per-layer residual whitening yield standardized patch scores $z$. (b) Sharing those scores, the linear map averages $z$ across layers, applies a Gaussian filter and averages the top 0.5\% of pixels into the image score ($7.64$). The nonlinear map instead compresses values as $\operatorname{asinh}(z)$ before layer averaging, adds pose-gated alignment and applies an image-guided filter to localize the defect. Shown VisA maps omit alignment and scale from the normal-image median to the maximum of each map.}
\label{fig:mechanism}
\end{figure*}

\subsection{Fine Maps at a Fixed Memory}
\label{sec:residuals}

LiNA pairs a fine patch grid with two readouts using only frozen encoders and normal training images (Figure~\ref{fig:mechanism}a). Specifically, we extract patch features from six layers each of DINOv3 ViT-B/16 on $672 \times 672$ inputs and DINOv2 ViT-L/14 on $560 \times 560$ inputs. The resulting $42 \times 42$ and $40 \times 40$ grids contain roughly twice as many patches as the customary $28 \times 28$ grid.

Three design choices keep this fine-grid search fast. First, because PatchCore's greedy coreset takes quadratic time and feature-space coverage alone does not guarantee higher P-AP \citep{chae2026composition}, LiNA skips selection and draws an equal number of random patches per training image. Second, each layer maintains a fixed ceiling of at most 131,072 patches regardless of input size or training-set volume. Third, a two-stage search uses half-precision cosine similarities to retrieve 64 candidates per patch and re-scores only those candidates in full precision. On five MVTec AD categories, capping memory size cuts search time by 59\% at a cost of 0.6 points of P-AP (Table~\ref{tab:app_cap}).

Given a query patch feature $q$, we retrieve its five nearest references $b_j$ in cosine distance $v_j$ and subtract their weighted mean,
\begin{equation}
r = q - \sum_{j=1}^{5} w_j b_j, \qquad w_j \propto \exp(-v_j/\tau),
\label{eq:residual}
\end{equation}
where $\tau$ is the median distance. We then subtract the image's mean residual over the half of its patches with the smallest residuals, removing global shifts such as exposure changes while keeping defects out of the baseline.

Normal patch residuals vary strongly along some directions and weakly along others. We therefore estimate their covariance $\Sigma$ on up to 64 training images (each scored with its own patches excluded from the memory) and regularize it toward the identity,
\begin{equation}
\Sigma_s = \Sigma + s\,\frac{\operatorname{tr}(\Sigma)}{d}\, I, \qquad s = 0.25,
\label{eq:whitening}
\end{equation}
where $d$ is the feature dimension. Standardizing the whitened norm $\| \Sigma_s^{-1/2} r \|_2$ by its mean and standard deviation on those held-out normal images yields the patch anomaly value $z$.

\subsection{Two Maps}

\paragraph{Linear map for ranking.}
To preserve strong defect peaks, we resize the twelve layer maps of standardized values $z$ to $256 \times 256$, average them without any saturating step, and apply a small Gaussian filter (Figure~\ref{fig:mechanism}b, top). Averaging the top 0.5\% of pixels then yields the image score ($7.64$ on the defective \emph{fryum} example).

\paragraph{Nonlinear map for localization.}
For localization, values are first compressed as $\operatorname{asinh}(z)$ before averaging across layers (Figure~\ref{fig:mechanism}b, bottom). To catch misplaced parts on objects with a consistent pose, we also add a pose-gated alignment term. Each test image is matched to up to 256 normal templates via coarse-to-fine shift search, and the portion of its standardized error exceeding one is compressed in the same way. A gate between 0 and 1 then scales this term according to normal-image pose stability, measured as the ratio between fixed-position and whole-image variation (Supplement~\ref{app:algo}). Finally, a guided filter \citep{he2013guided} guided by the input photograph sharpens the map along object boundaries. Because memory search, residuals and whitening are all shared, adding the second map requires only lightweight pixelwise operations and alignment.

\section{Experiments}
\label{sec:results}

\subsection{Protocol}
\label{sec:protocol}

\paragraph{Benchmarks.}
MVTec AD \citep{bergmannMVTecADComprehensive2019} contains 15 categories and VisA \citep{zou2022spot} contains 12, while Real-IAD \citep{wang2024realiad} spans 30 categories with five product views totaling 114,585 test views. KolektorSDD2 (KSDD2) \citep{bozic2021mixed} provides 1,004 test images of a single surface, of which 110 are defective.

\paragraph{Evaluation.}
LiNA runs with one fixed configuration across all benchmarks (Supplement~\ref{app:algo}). All methods share a single evaluator using $256 \times 256$ maps and seven category-averaged metrics: AUROC, AP and maximum F1 at both image and pixel levels, plus AUPRO up to 0.3 false-positive rate. MVTec AD and VisA average three memory seeds, whereas Real-IAD and KSDD2 use seed 0. Unless noted otherwise, 95\% bootstrap intervals resample categories, while paired comparisons on KSDD2 and in Section~\ref{sec:readouts} resample test images within each category.

\subsection{Main Results}
\label{sec:main_results}

\begin{figure*}[t]
\centering
\includegraphics[width=\textwidth]{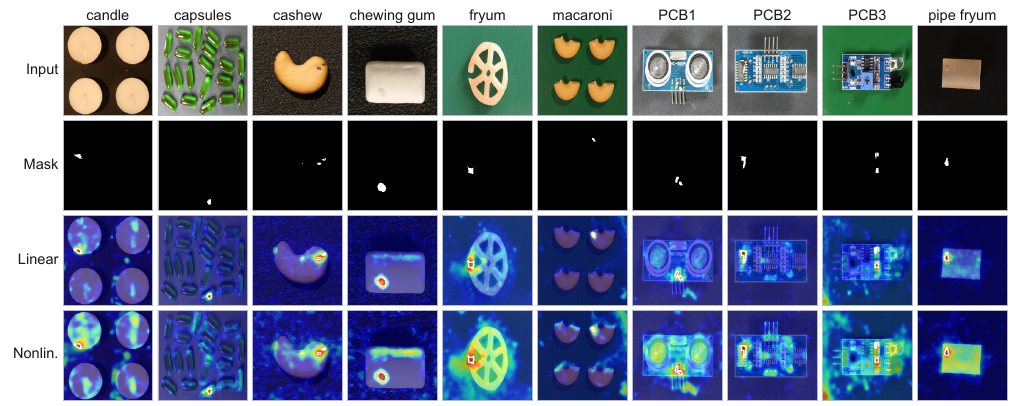}
\caption{Linear and nonlinear maps on ten VisA categories (no alignment), showing each category's median-size defect with white ground-truth contours, scaled from normal-image median to image maximum. The nonlinear map covers defects more evenly, while the linear map keeps peak-to-background contrast.}
\label{fig:qual}
\end{figure*}

\begin{table*}[t]
\centering
\caption{Results under one evaluator (\%). LiNA and ProCon (five memories per block) average three seeds. Image scores average the top 0.5\% of pixels for LiNA and 1\% for others; MuSc uses no normal images and keeps its own score. SubspaceAD is our implementation (Supplement~\ref{app:input}); numbers after encoders are input side lengths.}
\label{tab:main}
\scriptsize
\setlength{\tabcolsep}{2pt}
\begin{tabular}{@{}ll*{14}{c}@{}}
\toprule
 & & \multicolumn{7}{c}{MVTec AD} & \multicolumn{7}{c}{VisA} \\
\cmidrule(lr){3-9}\cmidrule(l){10-16}
 & & \multicolumn{3}{c}{Image} & \multicolumn{4}{c}{Pixel} & \multicolumn{3}{c}{Image} & \multicolumn{4}{c}{Pixel} \\
\cmidrule(lr){3-5}\cmidrule(lr){6-9}\cmidrule(lr){10-12}\cmidrule(l){13-16}
Method & Encoder, input & AUROC & AP & F1 & AUROC & AP & F1 & AUPRO & AUROC & AP & F1 & AUROC & AP & F1 & AUPRO \\
\midrule
\multicolumn{16}{@{}l}{\textit{Trained on normal images}} \\
Dinomaly & DINOv2 ViT-B, 392 & 99.70 & 99.83 & 99.17 & 98.38 & 68.84 & 68.91 & 94.84 & 98.96 & \textbf{99.02} & 96.81 & 99.00 & 50.84 & 54.22 & 95.07 \\
INP-Former & DINOv2 ViT-B, 392 & 99.68 & 99.91 & 99.31 & 98.39 & 70.51 & 69.58 & 95.62 & 98.64 & 98.78 & 95.85 & 98.10 & 48.74 & 52.80 & 93.31 \\
\midrule
\multicolumn{16}{@{}l}{\textit{Training-free}} \\
PatchCore & WideResNet-50, 224 & 99.14 & 99.77 & 98.64 & 98.04 & 64.89 & 64.50 & 92.64 & 94.62 & 95.77 & 92.27 & 97.99 & 48.77 & 49.73 & 88.65 \\
AnomalyDINO & DINOv2 ViT-S, 448 & 99.45 & 99.80 & 99.04 & 97.74 & 64.73 & 64.52 & 92.80 & 97.63 & 97.95 & 94.17 & 98.32 & 51.27 & 55.10 & 93.34 \\
SubspaceAD & DINOv2 ViT-L, 672 & 98.77 & 99.30 & 98.18 & 97.91 & 70.13 & 68.84 & 94.43 & 97.80 & 97.76 & 94.56 & 98.65 & 54.59 & 55.99 & 95.44 \\
MuSc & DINOv2 ViT-B, 518 & 96.33 & 98.32 & 96.89 & 97.56 & 70.64 & 67.89 & 94.42 & 90.21 & 90.78 & 87.53 & 98.29 & 44.26 & 48.01 & 90.05 \\
ProCon & DINOv2 ViT-B, 392 & 99.69 & 99.88 & 99.22 & 98.25 & 75.26 & 72.02 & 95.18 & 98.49 & 98.58 & 96.19 & 98.87 & 56.99 & 58.45 & 93.95 \\
LiNA & DINOv3 B, 672 + DINOv2 L, 560 & \textbf{99.86} & \textbf{99.95} & \textbf{99.34} & \textbf{99.04} & \textbf{83.68} & \textbf{77.18} & \textbf{97.61} & \textbf{99.13} & 98.96 & \textbf{97.20} & \textbf{99.42} & \textbf{67.44} & \textbf{65.12} & \textbf{96.55} \\
\bottomrule
\end{tabular}
\end{table*}

LiNA leads all pixel metrics and I-AUROC on both benchmarks (Table~\ref{tab:main}), beating the best per-category trained detector by 13.2 and 16.6 points of P-AP on MVTec AD and VisA, and ProCon by 8.4 and 10.5. Ranking with the nonlinear map alone would erase this VisA lead (97.77\%, Table~\ref{tab:ladder}).

Does the gain come merely from larger encoders? With one DINOv2 ViT-B/14 at 392 pixels, matching Dinomaly and INP-Former, our two maps reach 59.47\% P-AP and 99.07\% I-AUROC on VisA (Table~\ref{tab:control}), against 50.84\% and 98.96\% for Dinomaly.

Does a larger input alone close the gap? SubspaceAD reads 672 pixels yet trails LiNA by 13.6 and 12.9 points of P-AP. Enlarging four external detectors (AnomalyDINO, SubspaceAD, INP-Former, Dinomaly) to 672 pixels lifts P-AP by 2.8 to 7.9 points while I-AUROC shifts under 0.3 (Table~\ref{tab:app_inputs}), leaving LiNA ahead by 9.7 points on MVTec AD and 8.1 on VisA.

\begin{table*}[t]
\centering
\caption{Results on Real-IAD and KSDD2 with the same configuration (\%, seed 0). Real-IAD uses single views with one model per category; ProCon uses five memories per block. $^\dagger$Reported by \citet{luo2025inpformer} with their own evaluator.}
\label{tab:transfer}
\small
\setlength{\tabcolsep}{5pt}
\begin{tabular}{@{}ll*{7}{c}@{}}
\toprule
 & & \multicolumn{3}{c}{Image} & \multicolumn{4}{c}{Pixel} \\
\cmidrule(lr){3-5}\cmidrule(l){6-9}
Benchmark & Method & AUROC & AP & F1 & AUROC & AP & F1 & AUPRO \\
\midrule
Real-IAD & Dinomaly$^\dagger$ & 92.0 & --- & --- & 99.1 & 45.2 & --- & 95.1 \\
 & INP-Former$^\dagger$ & 92.1 & 89.7 & 83.1 & \textbf{99.2} & 48.1 & 50.9 & 95.6 \\
 & ProCon & 91.78 & 89.02 & 82.89 & 98.89 & 51.73 & 53.33 & 95.03 \\
 & LiNA & \textbf{92.63} & \textbf{90.67} & \textbf{83.88} & 99.13 & \textbf{62.51} & \textbf{60.27} & \textbf{96.49} \\
\midrule
KSDD2 & ProCon & 93.99 & 86.43 & 81.63 & 97.72 & 74.45 & 68.56 & 85.90 \\
 & LiNA & \textbf{96.40} & \textbf{90.48} & \textbf{86.27} & \textbf{99.74} & \textbf{80.85} & \textbf{72.43} & \textbf{96.19} \\
\bottomrule
\end{tabular}
\end{table*}

\paragraph{Real-IAD and KSDD2.}
Table~\ref{tab:transfer} tests two more benchmarks unchanged. On Real-IAD, LiNA beats reported INP-Former values by 14.4 points of P-AP and 9.4 points of pixel F1, while leading AUPRO and all three image metrics. Against ProCon, P-AP rises by 10.8 points on Real-IAD and 6.4 on KSDD2, and I-AUROC by 0.85 and 2.41 ($[0.44, 4.65]$ on KSDD2). ProCon also gains from finer grids (Table~\ref{tab:size}), yet trails LiNA by 4.0 points of P-AP on Real-IAD at a matched $42 \times 42$ grid (588 pixels). At a $64 \times 64$ grid (896 pixels), ProCon matches LiNA's Real-IAD P-AP (62.52\% versus 62.51\%) with costly coreset selection, while staying 3.6 and 4.0 points lower on MVTec AD and VisA and 2.2 lower in Real-IAD image AP ($[0.60, 3.91]$).

\subsection{Two Maps or One?}
\label{sec:readouts}

Extending the single-encoder analysis of Section~\ref{sec:why}, the bottom rows of Table~\ref{tab:ladder} repeat the readout comparison on the full detector. Over the nonlinear map, linear ranking raises I-AUROC by 1.36 points on VisA ($[0.97, 1.77]$) and 2.84 points on Real-IAD ($[2.74, 2.94]$). On MVTec AD, where defects are larger, both maps tie, while MPDD gains 1.94 points ($[0.24, 4.05]$, Supplement~\ref{app:further}).

Among single-map alternatives, the linear map with guided filtering and no compression performs strongest. Without alignment, however, it still trails the nonlinear map by 2.07 points of P-AP on MVTec AD and trails the linear map by 0.91 points of I-AUROC across ten Real-IAD categories ($[0.47, 1.42]$). Keeping both maps avoids that trade-off at negligible extra cost.

\subsection{Parts of the Localization Map}
\label{sec:components}

\begin{table}[t]
\centering
\caption{P-AP (\%) as localization-map parts are added.}
\label{tab:components}
\small
\setlength{\tabcolsep}{4pt}
\begin{tabular}{lccc}
\toprule
Map & MVTec AD & VisA & Real-IAD \\
\midrule
DINOv3 ViT-B only & 82.19 & 65.52 & 60.36 \\
DINOv2 ViT-L only & 81.59 & 66.80 & 61.05 \\
Both encoders & 82.89 & \textbf{67.44} & 62.30 \\
+ alignment (LiNA) & \textbf{83.68} & \textbf{67.44} & \textbf{62.51} \\
\bottomrule
\end{tabular}
\end{table}

As Table~\ref{tab:components} builds the localization map step by step, either encoder alone already surpasses every baseline in Table~\ref{tab:main} by at least 6.3 points of P-AP. Combining both encoders beats the stronger single encoder by 0.6 to 1.3 points on every benchmark, while pose-gated alignment adds another 0.8 points on MVTec AD and 0.2 on Real-IAD.

\paragraph{How fine should the grid be?}
Finer grids yield consistent but diminishing returns. Without alignment (seed 0), moving from $28 \times 28$ patches per encoder to LiNA's $42 \times 42$ and $40 \times 40$ grids lifts P-AP from 80.71\% to 82.85\% on MVTec AD and from 63.24\% to 67.46\% on VisA. Scaling further to $56 \times 56$ patches reaches only 83.17\% and 67.98\%, while adding 0.3 points on ten Real-IAD categories at a cost of 0.7 points in I-AUROC. LiNA therefore captures most of the localization gain using roughly half as many patches.

\paragraph{Cost.}
Without training, one category run on one RTX 4090 takes 129 s on MVTec AD and 228 s on VisA, covering memory, test set and ablated maps. Once loaded, one image takes 0.28 s (0.16 s without alignment): 51 ms for both encoders, 98 ms for search, 7 ms for residuals and both maps, and under 1 ms for the guided filter. Against exact search (0.79 s on bottle, 1.21 s on screw), our fixed-memory two-stage search runs 8 and 12 times faster while keeping at least 99.6\% of exact references.

\section{Scope and Limitations}
\label{sec:analysis}

Finer inputs help dense encoders such as DINOv2, DINOv3 and CNNs, whereas 224-pixel CLIP and ImageNet-supervised ViTs lose P-AP when their $14 \times 14$ position embeddings stretch fourfold (Table~\ref{tab:encsize}). On smaller MPDD and BTAD sets of larger parts, with 95\% category intervals spanning zero, guided filtering helps P-AP while compression lowers it (Table~\ref{tab:size}, Supplement~\ref{app:further}). LiNA runs two encoders at inference time, though either alone beats every baseline in Table~\ref{tab:main}. Finally, the image score pools a fixed 0.5\% area across benchmarks, even though smaller pools better suit the tiny defects of Real-IAD (Supplement~\ref{app:area}).

\section{Conclusion}
\label{sec:conclusion}

Saturated image AUROC made the $28 \times 28$ grid look sufficient while hiding large localization gains from finer inputs. Refining one map for sharper borders then exposes a second conflict, burying small defects inside pooled image scores. With fixed fine-grid memories, whitened dual-encoder residuals and separate linear and nonlinear readouts, LiNA resolves both without training. Input resolution and readout should thus be reported and matched like any other design choice.

\section*{LLM Usage Statement}
Generative AI tools assisted with research planning, implementation and analysis in the underlying project. They also helped draft this manuscript, prepare figures and check reported comparisons. The authors retain responsibility for the claims, references and interpretation.

\clearpage
{\small
\bibliographystyle{ieeenat_fullname}
\bibliography{references}
}

\clearpage
\onecolumn
\appendix
{\centering\Large\textbf{\thetitle}\\[0.5em]Supplementary Material\par}\bigskip
\suppressfloats[t]
\label{supp:start}
\raggedbottom

\section{Implementation Details}
\label{app:algo}

\paragraph{Input and memory.}
Images are resized and center-cropped to the input size of each encoder, $672 \times 672$ for DINOv3 ViT-B/16 and $560 \times 560$ for DINOv2 ViT-L/14, with patch tokens extracted from six layers per encoder. Every layer memory holds at most 131,072 normal patches drawn at random in equal counts from each training image, and the seed of this draw is the only source of randomness.

\paragraph{Residual statistics.}
The residual mean, covariance, and scale are estimated from at most 64 training images, with covariances accumulated in double precision. When one of these images is scored, its own patches are removed from the memory so that its residuals resemble those of an unseen normal image.

\paragraph{Alignment and guided filter.}
Using a pool of up to 256 normal images as templates, we search integer shifts of the feature grid from coarse to fine in both directions for each test image and take the matching error of the best templates.
The alignment gate compares normal-image feature variation at a fixed position against variation across all positions. Writing $\rho$ for this ratio, we set the gate to $\min(1, \max(0, (0.93-\rho)/0.15))$, which approaches 1 for fixed-pose objects and drops to 0 when position carries no information, and add the gated term to the nonlinear map with weight 0.5.
The guided filter \citep{he2013guided} uses the $256 \times 256$ color input as its guide, with a radius of 4 pixels and regularization $10^{-3}$.

\section{Input Size in Detail}
\label{app:input}

\paragraph{Setup.}
The comparison in Section~\ref{sec:size} follows the default settings of ProCon with DINOv2 ViT-B/14, using blocks 4, 5, 7, and 10, a 1\% greedy coreset per block, and five references. Images are resized to $8/7$ of the input size and center-cropped, and all maps are brought to $256 \times 256$ pixels before smoothing and scoring; Table~\ref{tab:app_sweep} lists the values behind Figure~\ref{fig:size}b.

\begin{table}[H]
\centering
\caption{Input-size sweep on eight MVTec AD categories (bottle, capsule, grid, leather, pill, tile, transistor, and zipper, \%, seed 0). \emph{Stored} denotes the fraction of training patches kept in memory; at 0.57\% and 0.34\%, memory holds the same number of patches as at 392 pixels.}
\label{tab:app_sweep}
\small
\begin{tabular}{ccccccc}
\toprule
Input & Grid & Stored & P-AP & AUPRO & I-AUROC \\
\midrule
392 & $28\times28$ & 1\% & 73.10 & 94.19 & 99.68 \\
518 & $37\times37$ & 0.57\% & 75.01 & 94.67 & 99.71 \\
518 & $37\times37$ & 1\% & 75.31 & 94.88 & 99.71 \\
672 & $48\times48$ & 0.34\% & 76.07 & 94.66 & 99.69 \\
672 & $48\times48$ & 1\% & 76.78 & 95.27 & 99.72 \\
784 & $56\times56$ & 1\% & 77.46 & 95.43 & 99.63 \\
896 & $64\times64$ & 1\% & \textbf{77.97} & \textbf{95.57} & \textbf{99.75} \\
\bottomrule
\end{tabular}
\end{table}

\paragraph{Other detectors on a larger input.}
We evaluate four additional detectors at two input sizes, running three with their official code. AnomalyDINO searches all normal patches and SubspaceAD measures the distance of a patch from their principal subspace, so neither requires training, whereas INP-Former trains one model per category for 200 epochs and Dinomaly trains one model per benchmark for 10,000 iterations. The two trained detectors resize images to $8/7$ of the input size and crop them as above, while AnomalyDINO and SubspaceAD read the full image. Their evaluated grids therefore span $28 \times 28$ patches at 448 pixels and $42 \times 42$ at 672, compared with $48 \times 48$ for the trained detectors.

For SubspaceAD, we implement the equations from the paper directly, averaging features from blocks 13 to 17 of DINOv2 ViT-L/14 and keeping the principal subspace that captures 99\% of the variance of all normal patches. The paper uses the larger ViT-G/14 at the same relative depth. At 672 pixels on MVTec AD and VisA, our version reaches 98.8\% and 97.8\% I-AUROC and 94.4\% and 95.4\% AUPRO, close to the 99.2\%, 98.2\%, 95.6\%, and 96.9\% reported with the evaluator of the paper. We omit the rotated copies of normal images added in the paper because they lower P-AP by 0.2 and 5.6 points.

Both INP-Former runs come from our re-execution, and at 392 pixels they achieve 69.79\% P-AP on MVTec AD and 48.83\% on VisA, close to the 70.51\% and 48.74\% in Table~\ref{tab:main}. Likewise, Dinomaly reaches 68.80\% and 53.32\%, matching the published 69.3\% and 53.2\%. Across all four detectors, Table~\ref{tab:app_inputs} reproduces the pattern of Table~\ref{tab:size}: enlarging the input raises P-AP, pixel F1, and AUPRO for every detector, yet I-AUROC does not reveal it.

\begin{table}[H]
\centering
\caption{Four additional detectors at two input sizes (\%), with the input size in pixels shown behind each name. LiNA is repeated from Table~\ref{tab:main}, where Dinomaly uses one model per category rather than one per benchmark as here. The last column gives the P-AP gain from the larger input in points, with a 95\% interval over categories.}
\label{tab:app_inputs}
\small
\setlength{\tabcolsep}{4pt}
\begin{tabular}{@{}ll*{7}{c}l@{}}
\toprule
 & & \multicolumn{3}{c}{Image} & \multicolumn{4}{c}{Pixel} & \\
\cmidrule(lr){3-5}\cmidrule(lr){6-9}
Benchmark & Detector, input & AUROC & AP & F1 & AUROC & AP & F1 & AUPRO & Gain in P-AP \\
\midrule
MVTec AD & AnomalyDINO, 448 & 99.45 & 99.80 & 99.04 & 97.74 & 64.73 & 64.52 & 92.80 &  \\
 & AnomalyDINO, 672 & 99.60 & 99.83 & 99.11 & 98.09 & 67.53 & 67.00 & 93.73 & $+2.81$ {\scriptsize$[1.30, 4.27]$} \\
 & SubspaceAD, 448 & 98.93 & 99.29 & 98.21 & 97.90 & 66.86 & 66.95 & 94.13 &  \\
 & SubspaceAD, 672 & 98.77 & 99.30 & 98.18 & 97.91 & 70.13 & 68.84 & 94.43 & $+3.27$ {\scriptsize$[1.85, 4.65]$} \\
 & INP-Former, 392 & 99.65 & 99.89 & 99.15 & 98.34 & 69.79 & 69.12 & 95.28 &  \\
 & INP-Former, 672 & 99.65 & 99.88 & 99.30 & 98.38 & 73.97 & 72.15 & 96.48 & $+4.19$ {\scriptsize$[2.39, 5.92]$} \\
 & Dinomaly, 392 & 99.62 & 99.79 & 99.15 & 98.30 & 68.80 & 68.87 & 94.47 &  \\
 & Dinomaly, 672 & 99.62 & 99.85 & \textbf{99.39} & 98.35 & 72.69 & 71.48 & 95.35 & $+3.89$ {\scriptsize$[1.90, 5.85]$} \\
 & LiNA, 672 + 560 & \textbf{99.86} & \textbf{99.95} & 99.34 & \textbf{99.04} & \textbf{83.68} & \textbf{77.18} & \textbf{97.61} &  \\
\midrule
VisA & AnomalyDINO, 448 & 97.63 & 97.95 & 94.17 & 98.32 & 51.27 & 55.10 & 93.34 &  \\
 & AnomalyDINO, 672 & 97.86 & 98.28 & 95.19 & 98.44 & 55.95 & 58.95 & 94.64 & $+4.68$ {\scriptsize$[3.05, 6.49]$} \\
 & SubspaceAD, 448 & 97.78 & 97.74 & 94.53 & 98.73 & 50.12 & 53.14 & 94.67 &  \\
 & SubspaceAD, 672 & 97.80 & 97.76 & 94.56 & 98.65 & 54.59 & 55.99 & 95.44 & $+4.47$ {\scriptsize$[2.61, 6.44]$} \\
 & INP-Former, 392 & 98.52 & 98.63 & 95.60 & 98.05 & 48.83 & 52.64 & 93.53 &  \\
 & INP-Former, 672 & 98.74 & 98.84 & 96.28 & 97.75 & 56.77 & 58.61 & 94.97 & $+7.94$ {\scriptsize$[2.90, 12.77]$} \\
 & Dinomaly, 392 & 98.72 & 98.87 & 96.02 & 98.67 & 53.32 & 55.74 & 94.35 &  \\
 & Dinomaly, 672 & 98.48 & 98.61 & 95.38 & 98.71 & 59.35 & 60.71 & 95.90 & $+6.03$ {\scriptsize$[3.77, 8.31]$} \\
 & LiNA, 672 + 560 & \textbf{99.13} & \textbf{98.96} & \textbf{97.20} & \textbf{99.42} & \textbf{67.44} & \textbf{65.12} & \textbf{96.55} &  \\
\bottomrule
\end{tabular}
\end{table}

\paragraph{Why the coreset does not scale.}
Greedy selection compares every normal patch against every patch already chosen, so building three memories on MVTec AD took 0.034 hours at 392 pixels and 0.56 hours at 896, and on VisA required 0.16 and 3.6 hours. Table~\ref{tab:app_cap} shows how capping the random memory of LiNA at 131,072 patches per layer bounds search time across five MVTec AD categories.

\begin{table}[H]
\centering
\caption{Memory size of LiNA on five MVTec AD categories (capsule, hazelnut, pill, screw, and transistor, seed 0, without alignment). P-AP and I-AUROC (\%) refer to the linear map, and search time covers all twelve layers over the test images and the 64 normal images that set the scale (198 images on average).}
\label{tab:app_cap}
\small
\begin{tabular}{lccc}
\toprule
Patches per layer & P-AP & I-AUROC & Search (s) \\
\midrule
All (341k to 690k) & 76.30 & 99.81 & 46.8 \\
131,072 (LiNA) & 75.73 & 99.75 & 19.3 \\
65,536 & 75.26 & 99.56 & 14.2 \\
32,768 & 74.60 & 99.31 & 11.3 \\
\bottomrule
\end{tabular}
\end{table}

\section{The Pooled Area in Detail}
\label{app:area}

\begin{figure}[t]
\centering
\includegraphics[width=0.6\textwidth]{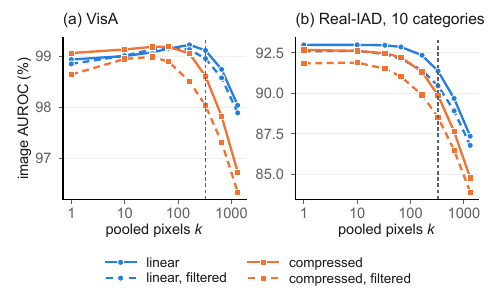}
\caption{Image AUROC as a function of the number $k$ of largest pixels averaged for the image score, comparing four maps from the same features. The dashed line marks 0.5\% of the pixels, the area used by LiNA, on (a) VisA and (b) the first ten Real-IAD categories in alphabetical order.}
\label{fig:area}
\end{figure}

Figure~\ref{fig:area} compares four maps across varying numbers $k$ of averaged pixels, keeping the Gaussian filter fixed on VisA to isolate the effect of scale. With only the single largest pixel or at $k=33$, compression changes I-AUROC by $+0.13$ and $+0.11$ points. By contrast, a signed square root and clipping at 5 cost 0.28 and 0.87 points at $k=327$ yet nothing at $k=33$, narrowing the gap between the linear and nonlinear maps from 1.09 to 0.09 points.

On the first ten categories of Real-IAD, whose median defects cover 60 to 225 pixels, the gap falls from 2.86 points at $k=327$ to 1.45 at $k=33$, leaving 1.14 points even for the single largest pixel. Averaging over the twelve layer maps also matters here: compressing each layer map individually costs 0.49 points even at $k=33$ ($[0.11, 0.92]$), because a defect visible only in some layers is averaged much like one covering only a few pixels. At the best VisA areas (164 pixels for the linear map and 33 for the nonlinear map), the linear map leads by 0.83 points ($[0.22, 1.49]$), gaining 1.59 points between $k=327$ and $k=33$ in all ten categories. On MVTec AD, the two maps differ by less than 0.1 points at both areas.

Two separate averages interact here, one over the pooled pixels and one across the twelve layer maps, and on VisA the full loss arises only when both act after compression. Compressing the finished map so that only pixels are averaged afterward loses 0.07 points at $k=327$, whereas compressing each layer map yet pooling only 33 pixels produces no loss.

\section{Two Further Components}
\label{app:frozen}

\paragraph{Joint readout.}
Letting $(s_{\mathrm{lin}}, s_{\mathrm{nl}})$ denote the image scores from the two maps, the joint readout compares this pair against those of the held-out normal images and averages a normalized distance over them, with no weight fitted to defects.

\paragraph{Color branch.}
The color branch stores $3 \times 3$ patches from the two chromatic channels of CIE Lab space as 18-dimensional vectors, scores each patch by its nearest neighbor, and adds the compressed score to the nonlinear map with weight 0.2. We compute squared distances in double precision because single-precision expansion cancels leading digits for patches of nearly equal color, causing errors up to 0.62 on one MVTec AD category.

Table~\ref{tab:app_frozen} extends LiNA with the joint readout, the color branch, and a stretch that lifts the 655 largest pixels of a map without changing their order, as in TARA \citep{coTARA}. While the color branch and stretch raise VisA P-AP by 0.8 points, they lower KSDD2 P-AP by 4.3 points. The joint readout alone adds 0.27 points of I-AUROC on Real-IAD ($[0.24, 0.31]$) and equals the linear map elsewhere, showing that image-ranking information resides almost entirely in the linear map, so LiNA uses neither. If a Real-IAD product is scored by the maximum over its five views, I-AUROC reaches 95.29\% for LiNA, 95.44\% for the extended version, and 95.81\% for ProCon.

\begin{table}[H]
\centering
\caption{LiNA and its extended version (\%). MVTec AD and VisA report means over three seeds, whereas Real-IAD and KSDD2 use seed 0; Real-IAD is scored by single views.}
\label{tab:app_frozen}
\small
\begin{tabular}{lcccccc}
\toprule
& \multicolumn{3}{c}{LiNA} & \multicolumn{3}{c}{Extended} \\
\cmidrule(lr){2-4}\cmidrule(lr){5-7}
Benchmark & I-AUROC & P-AP & AUPRO & I-AUROC & P-AP & AUPRO \\
\midrule
MVTec AD & 99.86 & 83.68 & 97.61 & 99.85 & 83.82 & 97.63 \\
VisA & 99.13 & 67.44 & 96.55 & 99.15 & 68.25 & 96.64 \\
Real-IAD & 92.63 & 62.51 & 96.49 & 92.87 & 61.92 & 96.51 \\
KSDD2 & 96.40 & 80.85 & 96.19 & 96.46 & 76.52 & 96.24 \\
\bottomrule
\end{tabular}
\end{table}

\section{Two Further Benchmarks and the Nearest Reference}
\label{app:further}

Table~\ref{tab:app_further} evaluates single maps computed from LiNA features without alignment at seed 0, keeping all parameters unchanged across MVTec AD, VisA, MPDD (six metal-part categories), and BTAD \citep{mishra2021vtadl} (three industrial products).

For image ranking, the linear map outperforms the nonlinear map by 1.94 points of I-AUROC on MPDD ($[0.24, 4.05]$ over categories) and by 1.02 points on BTAD ($[-0.03, 1.75]$). For localization, filtering improves P-AP on both benchmarks, whereas adding compression lowers it by 3.13 points on MPDD and 1.30 on BTAD, making the filtered linear map preferable for such small sets of large metal and industrial parts.

Compared with the distance to the nearest reference using the same features, memories, and Gaussian filter, the whitened residual of the linear map improves every one of the eight benchmark-metric pairs. It raises P-AP by 1.53 points on MVTec AD ($[-0.10, 3.41]$) and 0.76 on VisA ($[-1.45, 2.77]$), and lifts AUPRO by 0.78 ($[0.22, 1.42]$) and 1.19 points ($[0.61, 1.97]$).

\begin{table}[H]
\centering
\caption{Single maps on LiNA features (\%, seed 0, without alignment), where the image score averages the 327 largest pixels.}
\label{tab:app_further}
\footnotesize
\setlength{\tabcolsep}{4.5pt}
\begin{tabular}{lcccccccc}
\toprule
& \multicolumn{2}{c}{MVTec AD} & \multicolumn{2}{c}{VisA} & \multicolumn{2}{c}{MPDD} & \multicolumn{2}{c}{BTAD} \\
\cmidrule(lr){2-3}\cmidrule(lr){4-5}\cmidrule(lr){6-7}\cmidrule(lr){8-9}
Map & I-AUROC & P-AP & I-AUROC & P-AP & I-AUROC & P-AP & I-AUROC & P-AP \\
\midrule
Nearest reference & 99.79 & 78.54 & 98.65 & 64.75 & 97.73 & 61.35 & 95.25 & 76.17 \\
Linear & \textbf{99.86} & 80.07 & \textbf{99.12} & 65.50 & \textbf{97.94} & 63.14 & \textbf{96.44} & 78.90 \\
Linear, filter & 99.81 & 80.77 & 98.95 & \textbf{67.51} & 97.65 & \textbf{63.99} & 96.27 & \textbf{79.28} \\
Compression, filter & 99.79 & \textbf{82.85} & 98.03 & 67.46 & 96.00 & 60.85 & 95.41 & 77.98 \\
\bottomrule
\end{tabular}
\end{table}

\section{Defect Size and Loss of Rank}
\label{app:size}

Table~\ref{tab:app_size} lists the values behind Figure~\ref{fig:key}b, where defect size counts labeled pixels at $256 \times 256$ resolution. The first four groups cover defects smaller than the 327-pixel pooled area, where the loss in rank is concentrated.

\begin{table}[H]
\centering
\caption{Mean change in the percentile of a defective image among the normal images of its category when switching from the linear to the nonlinear map (VisA, 1,200 defective images, DINOv2 ViT-B/14).}
\label{tab:app_size}
\small
\begin{tabular}{lcccccc}
\toprule
Defect size (pixels) & $<50$ & 50--100 & 100--200 & 200--327 & 327--1000 & $>1000$ \\
\midrule
Images & 129 & 152 & 241 & 233 & 252 & 193 \\
Mean change & $-5.87$ & $-3.06$ & $-0.58$ & $-0.33$ & $-0.06$ & $-0.02$ \\
\bottomrule
\end{tabular}
\end{table}

\section{Compression and Filtering per Category}
\label{app:factorial}

Table~\ref{tab:app_factorial} reports the four combinations of Section~\ref{sec:factorial} for every VisA category together with the means on both benchmarks. The Gaussian and guided filters replace each other directly while all other steps stay identical.

\begin{table}[H]
\centering
\caption{P-AP and I-AUROC (\%, seed 0) for the four scale-and-filter combinations on LiNA features without alignment, where G denotes the Gaussian filter and E denotes the edge-preserving guided filter.}
\label{tab:app_factorial}
\small
\setlength{\tabcolsep}{4pt}
\begin{tabular}{lcccccccc}
\toprule
& \multicolumn{4}{c}{P-AP} & \multicolumn{4}{c}{I-AUROC} \\
\cmidrule(lr){2-5}\cmidrule(lr){6-9}
Category & linear, G & linear, E & asinh, G & asinh, E & linear, G & linear, E & asinh, G & asinh, E \\
\midrule
candle & 61.28 & 63.85 & 59.71 & 63.37 & 98.66 & 98.55 & 98.68 & 98.43 \\
capsules & 72.64 & 75.29 & 75.76 & 78.24 & 99.48 & 99.25 & 98.87 & 97.97 \\
cashew & 81.92 & 84.19 & 79.02 & 82.36 & 99.64 & 99.48 & 99.68 & 99.28 \\
chewinggum & 85.54 & 85.75 & 85.81 & 85.98 & 99.78 & 99.72 & 99.64 & 99.50 \\
fryum & 56.56 & 58.65 & 57.39 & 60.07 & 99.72 & 99.60 & 99.20 & 98.86 \\
macaroni1 & 55.64 & 59.19 & 56.50 & 57.78 & 99.54 & 99.09 & 98.06 & 96.67 \\
macaroni2 & 51.67 & 58.17 & 55.20 & 59.94 & 97.99 & 97.55 & 95.29 & 92.37 \\
PCB1 & 91.61 & 92.92 & 90.36 & 91.90 & 97.75 & 97.75 & 97.87 & 97.95 \\
PCB2 & 47.11 & 46.91 & 44.84 & 43.75 & 97.63 & 97.34 & 97.21 & 96.85 \\
PCB3 & 57.80 & 56.65 & 55.29 & 52.90 & 99.57 & 99.50 & 99.31 & 99.13 \\
PCB4 & 54.68 & 56.09 & 55.61 & 57.04 & 99.70 & 99.71 & 99.69 & 99.65 \\
pipe fryum & 69.59 & 72.41 & 72.23 & 76.12 & 99.92 & 99.94 & 99.82 & 99.74 \\
\midrule
VisA mean & 65.50 & 67.51 & 65.64 & 67.46 & 99.12 & 98.95 & 98.61 & 98.03 \\
MVTec AD mean & 80.07 & 80.77 & 81.79 & 82.85 & 99.86 & 99.81 & 99.85 & 99.79 \\
\bottomrule
\end{tabular}
\end{table}

\section{Other Encoders in Detail}
\label{app:encoders}

The transformer backbones take $448 \times 448$ inputs and use blocks 4, 5, 7, and 10, whereas WideResNet-50 takes $224 \times 224$ inputs and uses its second and third stages, so every encoder produces $28 \times 28$ patches. Features are normalized to unit length and projected to 512 dimensions by a random matrix, while each layer map is standardized using the mean and deviation from up to 32 training images held out from memory. Maps are averaged across layers at $256 \times 256$ pixels, with compression applied to each layer map before averaging.
\begin{table}[H]
\centering
\caption{Plain detector with additional encoders on VisA (\%, seed 0), without whitening and with all settings shared. \emph{Linear}, \emph{Filtered}, and \emph{Nonlinear} correspond to the first, second, and last rows of Table~\ref{tab:factorial}; image scores average $k=327$ pixels, and the last two columns report the I-AUROC change in points with 95\% intervals over categories.}
\label{tab:encoders}
\small
\setlength{\tabcolsep}{4.5pt}
\begin{tabular}{@{}lcccccccc@{}}
\toprule
& \multicolumn{3}{c}{P-AP} & \multicolumn{3}{c}{I-AUROC} & \multicolumn{2}{c}{Nonlinear $-$ linear, I-AUROC} \\
\cmidrule(lr){2-4}\cmidrule(lr){5-7}\cmidrule(l){8-9}
Encoder & Linear & Filtered & Nonlinear & Linear & Filtered & Nonlinear & $k=327$ & $k=33$ \\
\midrule
DINOv3 ViT-B/16 & 57.41 & \textbf{60.11} & 59.26 & \textbf{98.95} & 98.81 & 97.86 & $-1.09$ {\scriptsize$[-1.90, -0.46]$} & $-0.31$ {\scriptsize$[-0.52, -0.11]$} \\
CLIP ViT-B/16 & 50.79 & \textbf{53.39} & 52.72 & \textbf{97.31} & 96.97 & 95.54 & $-1.77$ {\scriptsize$[-2.96, -0.87]$} & $-0.62$ {\scriptsize$[-1.20, -0.23]$} \\
ImageNet ViT-B/16 & 53.27 & \textbf{55.79} & 54.75 & \textbf{96.69} & 96.43 & 94.98 & $-1.71$ {\scriptsize$[-2.82, -0.86]$} & $-0.47$ {\scriptsize$[-0.93, -0.04]$} \\
WideResNet-50 & \textbf{37.71} & 37.68 & 37.56 & \textbf{89.75} & 89.36 & 88.96 & $-0.79$ {\scriptsize$[-1.11, -0.47]$} & $-0.76$ {\scriptsize$[-1.07, -0.45]$} \\
\bottomrule
\end{tabular}
\end{table}

Table~\ref{tab:encoders} summarizes the VisA results using the same filters as Table~\ref{tab:factorial}, where WideResNet-50 gains nothing from refinement yet still loses rank. Table~\ref{tab:app_encoders} extends Table~\ref{tab:encoders} to MVTec AD and adds a second patch score, the distance to the nearest reference.

\begin{table}[H]
\centering
\caption{Extension of Table~\ref{tab:encoders} to MVTec AD and to the nearest-reference patch score (\%, seed 0).}
\label{tab:app_encoders}
\footnotesize
\setlength{\tabcolsep}{4pt}
\begin{tabular}{@{}lcccccccc@{}}
\toprule
& \multicolumn{3}{c}{P-AP} & \multicolumn{3}{c}{I-AUROC} & \multicolumn{2}{c}{Nonlinear $-$ linear, I-AUROC} \\
\cmidrule(lr){2-4}\cmidrule(lr){5-7}\cmidrule(l){8-9}
Encoder & Linear & Filtered & Nonlinear & Linear & Filtered & Nonlinear & $k=327$ & $k=33$ \\
\midrule
\multicolumn{9}{@{}l}{\emph{MVTec AD, residual from five references}} \\
DINOv3 ViT-B/16 & 77.33 & 78.57 & \textbf{80.00} & \textbf{99.53} & 99.52 & 99.40 & $-0.12$ {\scriptsize$[-0.29, 0.02]$} & $+0.04$ {\scriptsize$[-0.13, 0.22]$} \\
CLIP ViT-B/16 & 73.95 & 75.42 & \textbf{76.14} & \textbf{99.30} & 99.26 & 99.15 & $-0.14$ {\scriptsize$[-0.30, -0.02]$} & $+0.23$ {\scriptsize$[-0.05, 0.62]$} \\
ImageNet ViT-B/16 & 74.54 & 75.77 & \textbf{76.29} & 98.93 & \textbf{98.96} & 98.66 & $-0.28$ {\scriptsize$[-0.57, -0.03]$} & $+0.09$ {\scriptsize$[-0.17, 0.34]$} \\
WideResNet-50 & 61.45 & 61.25 & \textbf{62.86} & \textbf{97.95} & 97.72 & 97.70 & $-0.25$ {\scriptsize$[-0.55, -0.03]$} & $-0.26$ {\scriptsize$[-0.58, -0.02]$} \\
\midrule
\multicolumn{9}{@{}l}{\emph{VisA, distance to the nearest reference}} \\
DINOv3 ViT-B/16 & 55.54 & \textbf{58.31} & 56.93 & \textbf{98.76} & 98.57 & 97.59 & $-1.18$ {\scriptsize$[-2.03, -0.50]$} & $-0.38$ {\scriptsize$[-0.66, -0.13]$} \\
CLIP ViT-B/16 & 48.13 & \textbf{50.95} & 50.06 & \textbf{96.29} & 95.88 & 94.62 & $-1.68$ {\scriptsize$[-2.62, -0.87]$} & $-0.55$ {\scriptsize$[-0.97, -0.12]$} \\
ImageNet ViT-B/16 & 51.18 & \textbf{54.05} & 52.36 & \textbf{95.73} & 95.33 & 94.08 & $-1.65$ {\scriptsize$[-2.66, -0.86]$} & $-0.70$ {\scriptsize$[-1.24, -0.20]$} \\
WideResNet-50 & \textbf{36.00} & 35.96 & 35.97 & \textbf{86.73} & 86.27 & 85.99 & $-0.75$ {\scriptsize$[-1.03, -0.48]$} & $-0.51$ {\scriptsize$[-0.78, -0.26]$} \\
\midrule
\multicolumn{9}{@{}l}{\emph{MVTec AD, distance to the nearest reference}} \\
DINOv3 ViT-B/16 & 76.33 & 77.86 & \textbf{78.78} & \textbf{99.61} & 99.59 & 99.53 & $-0.07$ {\scriptsize$[-0.13, -0.02]$} & $+0.02$ {\scriptsize$[-0.11, 0.15]$} \\
CLIP ViT-B/16 & 72.93 & 74.79 & \textbf{74.86} & \textbf{99.38} & 99.38 & 99.30 & $-0.08$ {\scriptsize$[-0.21, 0.03]$} & $+0.17$ {\scriptsize$[-0.06, 0.43]$} \\
ImageNet ViT-B/16 & 72.76 & 74.43 & \textbf{74.52} & 98.93 & \textbf{98.94} & 98.76 & $-0.16$ {\scriptsize$[-0.42, 0.04]$} & $+0.20$ {\scriptsize$[-0.08, 0.49]$} \\
WideResNet-50 & 60.20 & 60.06 & \textbf{61.76} & \textbf{97.50} & 97.29 & 97.14 & $-0.35$ {\scriptsize$[-0.88, 0.02]$} & $-0.31$ {\scriptsize$[-0.77, 0.02]$} \\
\bottomrule
\end{tabular}
\end{table}

\section{Variation over Memory Seeds}
\label{app:seeds}

Table~\ref{tab:app_3seed} repeats the evaluation across three memories, showing standard deviations of at most 0.11 points in P-AP and 0.07 points in I-AUROC, which are small compared with the differences between the maps.

\begin{table}[H]
\centering
\caption{Mean and standard deviation over three memory seeds (\%). The first group scores images by the map in each row, while the second group lists the image readouts.}
\label{tab:app_3seed}
\small
\setlength{\tabcolsep}{4pt}
\begin{tabular}{lcccccc}
\toprule
& \multicolumn{3}{c}{MVTec AD} & \multicolumn{3}{c}{VisA} \\
\cmidrule(lr){2-4}\cmidrule(lr){5-7}
Variant & P-AP & AUPRO & I-AUROC & P-AP & AUPRO & I-AUROC \\
\midrule
Nonlinear, DINOv3 ViT-B & $82.19 \pm 0.03$ & $96.99 \pm 0.01$ & $99.72 \pm 0.02$ & $65.52 \pm 0.06$ & $95.88 \pm 0.03$ & $97.72 \pm 0.01$ \\
Nonlinear, DINOv2 ViT-L & $81.59 \pm 0.05$ & $97.23 \pm 0.01$ & $99.77 \pm 0.01$ & $66.80 \pm 0.07$ & $96.33 \pm 0.01$ & $97.92 \pm 0.07$ \\
Nonlinear, both encoders & $82.89 \pm 0.04$ & $97.39 \pm 0.01$ & $99.80 \pm 0.01$ & $67.44 \pm 0.06$ & $96.48 \pm 0.03$ & $98.03 \pm 0.02$ \\
+ alignment (LiNA) & $83.68 \pm 0.06$ & $97.61 \pm 0.03$ & $99.82 \pm 0.00$ & $67.44 \pm 0.05$ & $96.55 \pm 0.03$ & $97.77 \pm 0.02$ \\
+ color & $83.56 \pm 0.06$ & $97.60 \pm 0.02$ & $99.85 \pm 0.01$ & $66.55 \pm 0.10$ & $96.53 \pm 0.03$ & $97.37 \pm 0.03$ \\
+ color and stretch & $83.82 \pm 0.06$ & $97.63 \pm 0.03$ & -- & $68.25 \pm 0.11$ & $96.64 \pm 0.03$ & -- \\
\midrule
Linear map (LiNA) & -- & -- & $99.86 \pm 0.01$ & -- & -- & $99.13 \pm 0.03$ \\
Joint & -- & -- & $99.86 \pm 0.00$ & -- & -- & $99.16 \pm 0.06$ \\
Joint, with color & -- & -- & $99.85 \pm 0.01$ & -- & -- & $99.15 \pm 0.07$ \\
\bottomrule
\end{tabular}
\end{table}

\section{Results per Category}
\label{app:percat}

Tables~\ref{tab:app_mvtec}, \ref{tab:app_visa}, and \ref{tab:app_realiad} compare all methods category by category. LiNA and ProCon report means over three seeds, except on Real-IAD where LiNA uses seed 0.

\begin{table}[H]
\centering
\caption{Per-category results on MVTec AD (\%), with the best value of each category in bold. Encoders and settings follow Table~\ref{tab:main}, and AnomalyDINO uses ViT-S.}
\label{tab:app_mvtec}
\scriptsize
\setlength{\tabcolsep}{3pt}
\begin{tabular}{@{}l*{6}{c}@{}}
\toprule
Category & Dinomaly & INP-Former & PatchCore & AnomalyDINO & ProCon & LiNA \\
\midrule
\multicolumn{7}{@{}l}{\textit{Image AUROC / AP / F1}} \\
bottle & \textbf{100.0}/\textbf{100.0}/\textbf{100.0} & \textbf{100.0}/\textbf{100.0}/\textbf{100.0} & \textbf{100.0}/\textbf{100.0}/\textbf{100.0} & \textbf{100.0}/\textbf{100.0}/\textbf{100.0} & \textbf{100.0}/\textbf{100.0}/\textbf{100.0} & \textbf{100.0}/\textbf{100.0}/\textbf{100.0} \\
cable & \textbf{100.0}/\textbf{100.0}/\textbf{100.0} & \textbf{100.0}/\textbf{100.0}/\textbf{100.0} & 99.9/99.9/98.9 & 98.9/99.4/97.2 & 99.8/99.9/98.4 & 99.5/99.7/97.5 \\
capsule & 98.8/99.7/99.1 & 98.8/99.7/98.6 & 97.8/99.5/97.7 & 97.2/99.2/98.2 & 98.5/99.6/\textbf{99.2} & \textbf{99.3}/\textbf{99.9}/98.2 \\
carpet & 99.8/99.9/98.9 & \textbf{100.0}/\textbf{100.0}/99.4 & 98.6/99.6/97.2 & \textbf{100.0}/\textbf{100.0}/\textbf{100.0} & 99.9/\textbf{100.0}/99.4 & \textbf{100.0}/\textbf{100.0}/\textbf{100.0} \\
grid & 99.9/\textbf{100.0}/99.1 & \textbf{100.0}/\textbf{100.0}/\textbf{100.0} & 98.1/99.4/98.2 & \textbf{100.0}/\textbf{100.0}/\textbf{100.0} & 99.8/99.9/99.1 & \textbf{100.0}/\textbf{100.0}/\textbf{100.0} \\
hazelnut & \textbf{100.0}/\textbf{100.0}/\textbf{100.0} & \textbf{100.0}/\textbf{100.0}/\textbf{100.0} & \textbf{100.0}/\textbf{100.0}/\textbf{100.0} & \textbf{100.0}/\textbf{100.0}/\textbf{100.0} & \textbf{100.0}/\textbf{100.0}/\textbf{100.0} & \textbf{100.0}/\textbf{100.0}/\textbf{100.0} \\
leather & \textbf{100.0}/\textbf{100.0}/\textbf{100.0} & \textbf{100.0}/\textbf{100.0}/\textbf{100.0} & \textbf{100.0}/\textbf{100.0}/\textbf{100.0} & \textbf{100.0}/\textbf{100.0}/\textbf{100.0} & \textbf{100.0}/\textbf{100.0}/\textbf{100.0} & \textbf{100.0}/\textbf{100.0}/\textbf{100.0} \\
metal nut & \textbf{100.0}/\textbf{100.0}/\textbf{100.0} & \textbf{100.0}/\textbf{100.0}/\textbf{100.0} & \textbf{100.0}/\textbf{100.0}/99.5 & \textbf{100.0}/\textbf{100.0}/\textbf{100.0} & \textbf{100.0}/\textbf{100.0}/\textbf{100.0} & \textbf{100.0}/\textbf{100.0}/\textbf{100.0} \\
pill & 99.3/\textbf{99.9}/98.6 & 98.9/99.8/98.2 & 96.5/99.3/96.8 & 99.5/\textbf{99.9}/98.9 & 99.4/\textbf{99.9}/\textbf{99.3} & \textbf{99.7}/\textbf{99.9}/98.9 \\
screw & 98.9/99.6/96.4 & 97.8/99.2/95.5 & 98.2/99.4/96.2 & 97.4/99.2/95.7 & 98.5/99.5/96.6 & \textbf{99.7}/\textbf{99.9}/\textbf{98.7} \\
tile & \textbf{100.0}/\textbf{100.0}/\textbf{100.0} & \textbf{100.0}/\textbf{100.0}/\textbf{100.0} & 99.1/99.7/98.8 & \textbf{100.0}/\textbf{100.0}/\textbf{100.0} & \textbf{100.0}/\textbf{100.0}/\textbf{100.0} & \textbf{100.0}/\textbf{100.0}/\textbf{100.0} \\
toothbrush & \textbf{100.0}/\textbf{100.0}/\textbf{100.0} & \textbf{100.0}/\textbf{100.0}/\textbf{100.0} & \textbf{100.0}/\textbf{100.0}/\textbf{100.0} & \textbf{100.0}/\textbf{100.0}/\textbf{100.0} & \textbf{100.0}/\textbf{100.0}/\textbf{100.0} & \textbf{100.0}/\textbf{100.0}/\textbf{100.0} \\
transistor & 99.1/98.5/97.6 & 99.9/99.9/98.7 & \textbf{100.0}/\textbf{100.0}/\textbf{100.0} & 99.7/99.6/97.6 & 99.7/99.5/97.6 & 99.9/99.9/98.4 \\
wood & 99.7/\textbf{99.9}/98.4 & \textbf{99.8}/\textbf{99.9}/\textbf{99.2} & 99.3/99.8/97.5 & 99.6/\textbf{99.9}/98.3 & 99.6/\textbf{99.9}/98.6 & 99.7/\textbf{99.9}/98.4 \\
zipper & 99.9/\textbf{100.0}/99.6 & \textbf{100.0}/\textbf{100.0}/\textbf{100.0} & 99.7/99.9/98.7 & 99.5/99.9/99.6 & \textbf{100.0}/\textbf{100.0}/\textbf{100.0} & \textbf{100.0}/\textbf{100.0}/\textbf{100.0} \\
\midrule
Mean & 99.7/99.8/99.2 & 99.7/\textbf{99.9}/\textbf{99.3} & 99.1/99.8/98.6 & 99.5/99.8/99.0 & 99.7/\textbf{99.9}/99.2 & \textbf{99.9}/\textbf{99.9}/\textbf{99.3} \\
\midrule
\multicolumn{7}{@{}l}{\textit{Pixel AUROC / AP / F1 / AUPRO}} \\
bottle & 99.1/88.4/83.0/97.1 & 99.2/89.6/83.0/97.1 & 98.7/82.6/78.6/94.5 & 98.9/86.8/82.8/95.9 & 99.1/90.3/83.6/97.0 & \textbf{99.3}/\textbf{93.2}/\textbf{85.1}/\textbf{97.9} \\
cable & 98.4/77.7/75.0/93.8 & \textbf{98.8}/78.6/75.3/94.9 & 98.5/72.9/69.7/93.4 & 97.0/69.1/65.2/91.5 & 98.3/78.6/73.2/94.8 & \textbf{98.8}/\textbf{84.4}/\textbf{76.5}/\textbf{95.5} \\
capsule & 98.6/60.3/58.3/97.4 & 98.5/60.5/57.3/97.5 & 98.8/50.6/55.0/93.7 & 98.9/58.3/57.9/97.2 & 98.8/64.3/60.0/97.6 & \textbf{99.2}/\textbf{71.7}/\textbf{65.2}/\textbf{98.3} \\
carpet & 99.3/68.3/71.7/97.5 & 99.4/77.1/74.6/98.1 & 98.9/70.0/67.0/94.3 & 98.9/58.5/64.8/96.4 & 99.4/81.2/77.3/98.3 & \textbf{99.7}/\textbf{88.4}/\textbf{81.0}/\textbf{99.0} \\
grid & 99.4/55.5/59.5/97.2 & 99.5/62.7/62.6/97.8 & 98.5/44.6/47.0/91.9 & 99.0/46.5/49.0/96.1 & 99.0/69.7/66.5/96.1 & \textbf{99.7}/\textbf{77.7}/\textbf{70.9}/\textbf{98.5} \\
hazelnut & 99.5/83.6/77.7/96.9 & 99.5/82.7/78.1/96.8 & 98.7/65.3/65.9/95.2 & 99.5/85.5/78.7/96.5 & 99.5/84.7/80.2/97.8 & \textbf{99.7}/\textbf{93.9}/\textbf{87.5}/\textbf{98.0} \\
leather & 99.3/51.7/54.5/97.8 & 99.3/52.1/54.2/98.3 & 99.3/54.2/53.8/96.6 & 98.8/36.6/40.5/95.7 & 99.4/64.9/62.5/98.6 & \textbf{99.7}/\textbf{74.6}/\textbf{68.3}/\textbf{99.3} \\
metal nut & 97.0/81.2/86.1/94.8 & 96.9/80.5/86.3/94.7 & 98.4/89.9/86.3/94.1 & 97.7/81.9/86.0/94.9 & 97.4/83.7/87.0/95.2 & \textbf{98.7}/\textbf{91.7}/\textbf{90.6}/\textbf{97.1} \\
pill & 97.7/72.8/68.9/96.9 & 96.3/67.5/67.1/97.1 & 97.5/\textbf{79.7}/\textbf{74.5}/94.2 & \textbf{97.8}/75.5/73.5/96.7 & 96.7/75.6/70.2/96.9 & 96.8/73.8/67.9/\textbf{97.5} \\
screw & \textbf{99.7}/62.4/60.3/\textbf{98.4} & 99.6/64.4/60.3/98.1 & 99.4/46.2/48.4/96.3 & 99.2/55.1/54.7/95.8 & 98.7/65.0/61.4/96.0 & 99.3/\textbf{73.2}/\textbf{68.7}/96.8 \\
tile & 97.7/71.4/74.9/87.4 & 97.8/72.7/75.8/89.5 & 95.6/61.8/68.9/81.9 & 95.3/64.8/65.5/80.5 & 97.7/77.8/79.8/89.4 & \textbf{99.4}/\textbf{93.7}/\textbf{86.7}/\textbf{97.7} \\
toothbrush & 99.0/54.7/64.5/95.8 & 99.0/55.2/65.6/95.2 & 98.7/58.9/62.5/89.4 & 99.2/69.0/69.2/95.9 & 99.1/69.7/72.0/96.7 & \textbf{99.7}/\textbf{86.4}/\textbf{80.6}/\textbf{98.1} \\
transistor & 94.7/64.6/61.2/82.2 & 96.2/68.9/65.8/89.6 & 96.2/69.8/64.8/91.0 & 95.6/66.6/62.3/79.8 & 95.5/70.8/65.6/83.7 & \textbf{97.4}/\textbf{79.7}/\textbf{72.2}/\textbf{94.3} \\
wood & 97.2/66.3/67.3/93.5 & 97.4/72.5/68.4/94.1 & 94.8/56.8/55.6/88.0 & 95.9/67.0/67.0/92.8 & 97.2/79.4/72.5/94.9 & \textbf{98.8}/\textbf{87.4}/\textbf{78.1}/\textbf{97.7} \\
zipper & 98.9/73.6/70.6/95.9 & 98.4/72.8/69.5/95.4 & 98.8/69.9/69.5/95.1 & 94.4/49.7/50.7/86.4 & 98.0/73.2/68.4/94.7 & \textbf{99.5}/\textbf{85.4}/\textbf{78.1}/\textbf{98.4} \\
\midrule
Mean & 98.4/68.8/68.9/94.8 & 98.4/70.5/69.6/95.6 & 98.0/64.9/64.5/92.6 & 97.7/64.7/64.5/92.8 & 98.3/75.3/72.0/95.2 & \textbf{99.0}/\textbf{83.7}/\textbf{77.2}/\textbf{97.6} \\
\bottomrule
\end{tabular}
\end{table}

\begin{table}[H]
\centering
\caption{Per-category results on VisA (\%), with the best value of each category in bold. Encoders and settings follow Table~\ref{tab:main}, and AnomalyDINO uses ViT-S.}
\label{tab:app_visa}
\scriptsize
\setlength{\tabcolsep}{3pt}
\begin{tabular}{@{}l*{6}{c}@{}}
\toprule
Category & Dinomaly & INP-Former & PatchCore & AnomalyDINO & ProCon & LiNA \\
\midrule
\multicolumn{7}{@{}l}{\textit{Image AUROC / AP / F1}} \\
candle & 98.1/98.1/93.7 & 98.7/98.7/94.5 & \textbf{99.5}/\textbf{99.5}/\textbf{96.4} & 97.1/97.4/91.7 & 98.7/98.6/95.0 & 98.7/98.8/94.2 \\
capsules & 98.8/99.2/98.0 & 99.0/99.3/\textbf{98.5} & 76.2/86.0/79.7 & \textbf{99.4}/99.6/98.0 & 98.8/99.2/97.7 & \textbf{99.4}/\textbf{99.7}/98.4 \\
cashew & 98.9/99.5/98.0 & 97.8/99.0/95.1 & 98.0/99.0/95.0 & 97.6/98.8/94.9 & 99.3/99.6/98.0 & \textbf{99.6}/\textbf{99.8}/\textbf{98.5} \\
chewinggum & \textbf{99.9}/\textbf{99.9}/\textbf{99.0} & 99.6/99.8/\textbf{99.0} & 99.0/99.6/98.0 & 98.8/99.5/97.0 & 99.1/99.7/\textbf{99.0} & 99.8/\textbf{99.9}/98.8 \\
fryum & 99.5/99.7/\textbf{98.0} & 99.4/99.7/97.5 & 95.3/97.9/91.3 & 99.0/99.6/97.0 & 98.7/99.4/96.3 & \textbf{99.7}/\textbf{99.8}/\textbf{98.0} \\
macaroni1 & 98.4/98.4/94.1 & 97.2/97.4/90.8 & 97.2/97.1/93.7 & 97.0/97.5/90.5 & 97.4/97.3/93.3 & \textbf{99.4}/\textbf{99.4}/\textbf{97.2} \\
macaroni2 & 97.6/\textbf{97.6}/92.7 & 96.3/96.4/90.7 & 76.3/75.5/73.9 & 90.2/89.1/85.0 & 94.6/94.1/89.2 & \textbf{98.1}/97.3/\textbf{96.4} \\
pcb1 & \textbf{99.0}/\textbf{98.9}/\textbf{96.6} & 98.7/98.5/95.5 & 98.9/98.8/96.1 & 98.9/\textbf{98.9}/94.1 & 98.8/98.8/95.8 & 98.1/97.8/95.1 \\
pcb2 & \textbf{98.4}/97.5/\textbf{97.5} & 98.2/97.6/95.5 & 97.6/\textbf{98.1}/93.7 & 96.8/97.4/90.8 & 97.6/97.0/95.5 & 97.5/95.9/95.7 \\
pcb3 & 99.4/99.4/96.6 & 99.2/99.3/96.0 & 98.1/98.2/93.3 & 98.3/98.5/94.9 & 99.5/99.5/96.5 & \textbf{99.6}/\textbf{99.6}/\textbf{96.9} \\
pcb4 & \textbf{99.9}/\textbf{99.9}/98.5 & 99.8/99.8/98.5 & 99.8/99.8/98.0 & 99.7/99.6/97.5 & \textbf{99.9}/\textbf{99.9}/\textbf{99.0} & 99.7/99.7/97.7 \\
pipe fryum & 99.7/99.9/99.0 & 99.7/99.8/98.5 & 99.6/99.8/98.0 & 98.9/99.5/98.5 & 99.5/99.8/99.0 & \textbf{99.9}/\textbf{100.0}/\textbf{99.5} \\
\midrule
Mean & 99.0/\textbf{99.0}/96.8 & 98.6/98.8/95.8 & 94.6/95.8/92.3 & 97.6/97.9/94.2 & 98.5/98.6/96.2 & \textbf{99.1}/\textbf{99.0}/\textbf{97.2} \\
\midrule
\multicolumn{7}{@{}l}{\textit{Pixel AUROC / AP / F1 / AUPRO}} \\
candle & 99.5/42.6/49.0/95.0 & 99.4/44.6/49.0/95.5 & 99.0/35.3/42.3/93.9 & 98.5/43.9/47.1/94.3 & 99.3/52.1/52.9/94.7 & \textbf{99.7}/\textbf{64.2}/\textbf{61.1}/\textbf{97.6} \\
capsules & \textbf{99.6}/63.5/63.8/98.3 & 99.5/67.0/65.5/98.3 & 98.1/68.1/66.1/83.1 & 96.2/54.2/60.1/95.9 & 99.0/70.1/66.8/98.1 & \textbf{99.6}/\textbf{77.8}/\textbf{72.9}/\textbf{98.7} \\
cashew & 98.4/66.2/63.1/94.5 & 92.2/53.8/56.0/89.3 & 98.5/63.9/62.5/92.9 & 99.6/74.5/73.7/95.3 & 98.3/70.7/68.6/93.4 & \textbf{99.7}/\textbf{87.4}/\textbf{80.6}/\textbf{97.9} \\
chewinggum & 99.1/66.3/65.3/89.9 & 99.4/61.3/67.0/92.9 & 98.1/47.7/47.3/81.4 & 99.3/70.3/66.8/90.9 & 99.0/74.9/72.5/87.4 & \textbf{99.5}/\textbf{86.0}/\textbf{80.7}/\textbf{93.4} \\
fryum & 96.5/48.4/52.1/94.1 & 95.8/44.7/49.5/92.8 & 92.6/46.6/50.4/80.6 & 97.4/52.0/58.2/93.0 & 96.1/49.3/53.7/92.1 & \textbf{97.9}/\textbf{62.3}/\textbf{62.8}/\textbf{94.8} \\
macaroni1 & 99.7/34.3/39.5/97.3 & 99.4/35.4/41.2/95.0 & 99.4/32.4/35.4/95.0 & 99.7/38.2/41.8/97.9 & 99.4/40.0/44.4/95.3 & \textbf{99.8}/\textbf{53.6}/\textbf{50.6}/\textbf{98.0} \\
macaroni2 & \textbf{99.8}/27.3/37.2/98.9 & \textbf{99.8}/27.4/36.8/98.7 & 96.9/17.9/27.1/86.9 & 99.3/31.0/39.3/98.0 & 99.7/35.1/43.8/98.7 & \textbf{99.8}/\textbf{60.1}/\textbf{59.6}/\textbf{99.1} \\
pcb1 & 99.7/86.3/79.2/95.3 & 99.6/86.5/78.7/94.8 & 99.5/87.0/80.4/93.0 & 99.1/85.6/78.6/93.6 & 99.6/87.3/79.8/95.8 & \textbf{99.8}/\textbf{92.6}/\textbf{85.4}/\textbf{97.7} \\
pcb2 & 98.8/37.1/43.6/91.6 & 98.2/40.2/43.5/88.1 & 98.4/25.4/32.1/87.0 & 96.2/32.5/42.1/84.9 & 99.0/\textbf{41.0}/\textbf{48.8}/90.3 & \textbf{99.3}/38.1/48.3/\textbf{94.5} \\
pcb3 & 99.1/30.9/42.2/\textbf{95.0} & 99.0/30.8/40.5/93.1 & 98.8/\textbf{46.0}/42.3/89.2 & 97.3/38.7/45.3/88.8 & 99.2/43.7/\textbf{46.9}/93.0 & \textbf{99.3}/45.0/43.9/94.9 \\
pcb4 & 98.8/50.7/52.5/94.1 & 95.9/38.4/44.2/85.7 & 97.5/48.6/48.6/86.7 & 98.1/40.2/43.4/91.5 & 98.8/54.8/54.5/92.9 & \textbf{98.9}/\textbf{59.6}/\textbf{56.0}/\textbf{94.5} \\
pipe fryum & 99.1/56.4/63.2/96.8 & 98.9/54.7/61.7/95.6 & 98.9/66.5/62.4/94.0 & 99.2/54.2/64.8/95.9 & 99.2/64.9/68.6/95.6 & \textbf{99.7}/\textbf{82.5}/\textbf{79.7}/\textbf{97.5} \\
\midrule
Mean & 99.0/50.8/54.2/95.1 & 98.1/48.7/52.8/93.3 & 98.0/48.8/49.7/88.6 & 98.3/51.3/55.1/93.3 & 98.9/57.0/58.4/94.0 & \textbf{99.4}/\textbf{67.4}/\textbf{65.1}/\textbf{96.5} \\
\bottomrule
\end{tabular}
\end{table}

\begin{table}[H]
\centering
\caption{Per-category results on Real-IAD (\%, single views), with the better value of each pair in bold.}
\label{tab:app_realiad}
\scriptsize
\setlength{\tabcolsep}{3pt}
\begin{tabular}{@{}l*{14}{c}@{}}
\toprule
 & \multicolumn{7}{c}{ProCon} & \multicolumn{7}{c}{LiNA} \\
\cmidrule(lr){2-8}\cmidrule(l){9-15}
 & \multicolumn{3}{c}{Image} & \multicolumn{4}{c}{Pixel} & \multicolumn{3}{c}{Image} & \multicolumn{4}{c}{Pixel} \\
\cmidrule(lr){2-4}\cmidrule(lr){5-8}\cmidrule(lr){9-11}\cmidrule(l){12-15}
Category & AUROC & AP & F1 & AUROC & AP & F1 & AUPRO & AUROC & AP & F1 & AUROC & AP & F1 & AUPRO \\
\midrule
audiojack & \textbf{92.6} & \textbf{88.5} & \textbf{79.3} & \textbf{99.6} & 58.6 & 58.9 & \textbf{97.1} & 88.3 & 84.2 & 73.9 & 99.0 & \textbf{66.8} & \textbf{65.5} & 93.5 \\
bottle cap & 92.9 & 91.0 & 82.8 & \textbf{99.8} & 44.0 & 42.9 & \textbf{98.7} & \textbf{95.6} & \textbf{94.9} & \textbf{85.6} & 99.7 & \textbf{60.1} & \textbf{57.6} & 98.0 \\
button battery & \textbf{89.9} & 90.4 & \textbf{86.5} & \textbf{99.2} & 50.1 & 58.7 & 93.7 & 88.1 & \textbf{91.2} & 81.8 & 99.0 & \textbf{68.3} & \textbf{63.5} & \textbf{94.5} \\
end cap & 90.3 & 89.8 & 86.5 & 99.3 & 32.6 & 39.8 & 97.3 & \textbf{91.3} & \textbf{91.1} & \textbf{87.4} & \textbf{99.5} & \textbf{34.9} & \textbf{40.6} & \textbf{98.0} \\
eraser & 94.3 & 92.8 & 83.0 & 99.7 & 52.9 & 53.5 & 98.0 & \textbf{96.0} & \textbf{94.6} & \textbf{86.9} & \textbf{99.8} & \textbf{67.3} & \textbf{61.7} & \textbf{99.1} \\
fire hood & 86.3 & 78.7 & 70.6 & \textbf{99.5} & 42.8 & 47.5 & 95.9 & \textbf{91.9} & \textbf{86.6} & \textbf{80.0} & \textbf{99.5} & \textbf{50.9} & \textbf{51.6} & \textbf{96.9} \\
mint & 83.0 & 82.4 & 74.6 & \textbf{98.0} & 30.9 & 40.0 & 86.3 & \textbf{84.9} & \textbf{84.8} & \textbf{76.3} & 97.7 & \textbf{41.1} & \textbf{46.9} & \textbf{90.2} \\
mounts & \textbf{88.2} & \textbf{76.8} & 77.8 & 99.3 & 46.6 & 47.8 & 93.7 & 87.4 & 74.1 & \textbf{78.5} & \textbf{99.6} & \textbf{54.2} & \textbf{56.7} & \textbf{98.4} \\
pcb & 94.6 & 96.7 & 89.7 & 99.6 & 64.6 & 63.3 & 97.1 & \textbf{94.7} & \textbf{96.8} & \textbf{89.9} & \textbf{99.7} & \textbf{78.9} & \textbf{73.3} & \textbf{97.3} \\
phone battery & 93.5 & 90.9 & 83.6 & 99.6 & \textbf{69.8} & \textbf{64.3} & 97.4 & \textbf{95.6} & \textbf{94.5} & \textbf{87.2} & \textbf{99.8} & 66.2 & 60.2 & \textbf{98.6} \\
plastic nut & 94.1 & 89.3 & \textbf{82.4} & 99.8 & 56.4 & 54.8 & 98.5 & \textbf{94.3} & \textbf{90.0} & 82.1 & \textbf{99.9} & \textbf{67.6} & \textbf{62.4} & \textbf{99.2} \\
plastic plug & 90.1 & 86.4 & 76.2 & 99.1 & 37.6 & 42.0 & 95.8 & \textbf{93.0} & \textbf{90.5} & \textbf{81.3} & \textbf{99.5} & \textbf{53.2} & \textbf{52.2} & \textbf{97.8} \\
porcelain doll & 84.3 & 71.1 & 69.6 & 98.9 & 34.4 & 39.0 & 94.6 & \textbf{91.4} & \textbf{85.4} & \textbf{76.1} & \textbf{99.6} & \textbf{52.9} & \textbf{53.1} & \textbf{98.3} \\
regulator & \textbf{88.5} & \textbf{79.4} & \textbf{69.4} & \textbf{99.6} & 54.3 & \textbf{56.6} & \textbf{97.2} & 83.6 & 71.5 & 63.1 & 99.5 & \textbf{55.3} & 54.7 & 96.9 \\
rolled strip base & \textbf{99.5} & \textbf{99.7} & \textbf{98.4} & 99.8 & 40.9 & 48.1 & 98.7 & 99.2 & 99.6 & 97.1 & \textbf{99.9} & \textbf{77.5} & \textbf{71.9} & \textbf{99.4} \\
sim card set & 97.4 & 97.7 & 91.6 & 99.4 & 68.8 & 64.5 & 94.2 & \textbf{97.5} & \textbf{97.8} & \textbf{92.4} & \textbf{99.7} & \textbf{82.0} & \textbf{74.6} & \textbf{98.0} \\
switch & \textbf{98.4} & \textbf{98.7} & \textbf{93.8} & 97.6 & 70.1 & 67.3 & 97.1 & 97.8 & 98.3 & 93.0 & \textbf{99.6} & \textbf{80.4} & \textbf{72.0} & \textbf{98.5} \\
tape & 98.4 & 97.4 & \textbf{92.3} & \textbf{99.8} & 64.7 & 61.0 & 99.1 & \textbf{98.5} & \textbf{97.7} & 92.1 & \textbf{99.8} & \textbf{75.5} & \textbf{69.5} & \textbf{99.2} \\
terminalblock & \textbf{98.2} & \textbf{98.5} & \textbf{93.8} & 99.8 & 61.8 & 58.8 & 99.1 & 95.0 & 95.8 & 88.7 & \textbf{99.9} & \textbf{73.8} & \textbf{68.5} & \textbf{99.2} \\
toothbrush & \textbf{88.6} & \textbf{89.5} & \textbf{83.2} & \textbf{96.7} & 38.6 & 44.0 & \textbf{89.7} & 83.2 & 83.6 & 79.3 & 96.6 & \textbf{40.5} & \textbf{45.0} & 89.4 \\
toy & 87.8 & 87.5 & 86.6 & \textbf{93.5} & 27.4 & 36.4 & \textbf{91.1} & \textbf{92.5} & \textbf{94.7} & \textbf{86.9} & 93.3 & \textbf{35.8} & \textbf{39.7} & 90.6 \\
toy brick & 80.4 & 76.7 & 68.5 & 96.9 & 41.7 & 45.4 & 81.8 & \textbf{87.6} & \textbf{85.7} & \textbf{76.1} & \textbf{97.8} & \textbf{51.6} & \textbf{52.8} & \textbf{87.9} \\
transistor1 & \textbf{97.9} & \textbf{98.4} & \textbf{93.8} & \textbf{99.5} & 62.1 & 58.9 & \textbf{97.8} & 97.6 & 98.2 & 93.3 & \textbf{99.5} & \textbf{69.5} & \textbf{63.6} & 97.5 \\
u block & \textbf{94.1} & 90.8 & 81.5 & 99.6 & 59.9 & 60.7 & 97.1 & \textbf{94.1} & \textbf{91.6} & \textbf{82.2} & \textbf{99.8} & \textbf{70.6} & \textbf{67.1} & \textbf{98.6} \\
usb & \textbf{94.8} & \textbf{93.8} & \textbf{87.1} & 99.3 & 53.5 & 54.4 & 97.9 & 94.4 & 93.2 & 86.3 & \textbf{99.5} & \textbf{61.5} & \textbf{58.6} & \textbf{98.3} \\
usb adaptor & 84.3 & 77.1 & 71.6 & 99.2 & 37.0 & 41.1 & 94.4 & \textbf{86.6} & \textbf{81.8} & \textbf{74.0} & \textbf{99.7} & \textbf{52.5} & \textbf{52.3} & \textbf{97.3} \\
vcpill & 94.5 & 93.8 & 85.0 & 98.8 & 69.2 & 68.0 & 92.7 & \textbf{96.0} & \textbf{95.3} & \textbf{87.9} & \textbf{99.1} & \textbf{78.1} & \textbf{73.5} & \textbf{95.2} \\
wooden beads & 90.9 & 89.7 & 81.8 & 99.2 & 57.4 & 57.7 & 93.0 & \textbf{92.3} & \textbf{92.0} & \textbf{83.2} & \textbf{99.4} & \textbf{69.6} & \textbf{65.1} & \textbf{96.1} \\
woodstick & 86.8 & 77.8 & 69.7 & 98.1 & 57.7 & 58.0 & 89.9 & \textbf{91.0} & \textbf{84.7} & \textbf{76.8} & \textbf{99.3} & \textbf{70.7} & \textbf{67.3} & \textbf{94.8} \\
zipper & 99.1 & 99.5 & 96.3 & 98.7 & 65.2 & 66.3 & 96.3 & \textbf{99.3} & \textbf{99.6} & \textbf{96.9} & \textbf{99.3} & \textbf{67.9} & \textbf{66.8} & \textbf{97.6} \\
\midrule
Mean & 91.8 & 89.0 & 82.9 & 98.9 & 51.7 & 53.3 & 95.0 & \textbf{92.6} & \textbf{90.7} & \textbf{83.9} & \textbf{99.1} & \textbf{62.5} & \textbf{60.3} & \textbf{96.5} \\
\bottomrule
\end{tabular}
\end{table}

\section{Evaluation Details}
\label{app:repro}

Confidence intervals use 10,000 bootstrap resamples, except for Tables~\ref{tab:encoders} and \ref{tab:app_encoders}, which use 4,000. Benchmark-level intervals in Tables~\ref{tab:size}, \ref{tab:app_inputs}, \ref{tab:encoders}, and \ref{tab:app_encoders} and Sections~\ref{sec:size}, \ref{sec:why}, and \ref{sec:main_results} resample category means, whereas the paired readout comparisons on KSDD2, in Section~\ref{sec:readouts}, and in Supplement~\ref{app:frozen} resample normal and defective test images separately within each category.

On KSDD2, after cropping, 2 of the 110 defective images contain no labeled pixel, yet both remain defective at the image level.

\end{document}